\documentclass[letterpaper]{article} 
\usepackage[preprint]{aaai2027}    

\usepackage[hyphens]{url}            
\usepackage{graphicx}                
\usepackage{natbib}                  
\usepackage{caption}                 
\usepackage{amsmath}
\usepackage{amssymb}
\usepackage{mathtools}
\usepackage{amsthm}

\usepackage{multirow}
\usepackage{booktabs}
\usepackage[capitalize,noabbrev]{cleveref}
\crefname{section}{Appendix}{Appendices}
\usepackage{algorithm}
\usepackage{algorithmic}

\usepackage{microtype}
\usepackage[table]{xcolor}
\theoremstyle{plain}
\newtheorem{theorem}{Theorem}[section]
\newtheorem{proposition}[theorem]{Proposition}

\newtheorem{corollary}[theorem]{Corollary}

\theoremstyle{definition}

\theoremstyle{remark}

\title{
\raisebox{-0.2cm}
{\includegraphics[height=0.8cm]{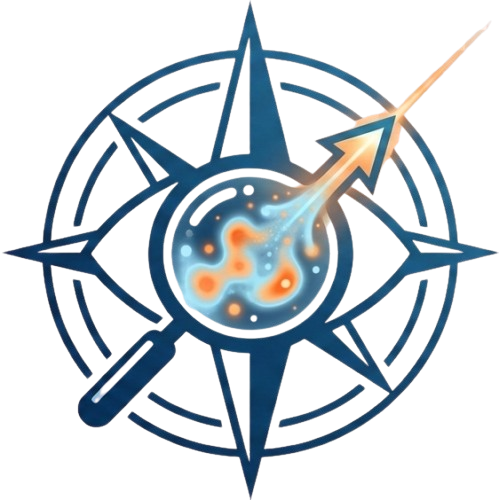}}
  From Hesitation to Decision: Guiding Robotic Actions through Introspective Attention Dynamics
}

\author{
    Yanzhuo Fu\textsuperscript{1,*},
    Yilin Gao\textsuperscript{1,*},
    Xinyi Liu\textsuperscript{1},
    Shiyi Mu\textsuperscript{1},
    Shugong Xu\textsuperscript{2,\dag}
}

\affiliations{
    \textsuperscript{1}Shanghai University\\
    \textsuperscript{2}Xi'an Jiaotong-Liverpool University\\
    shangdafuyanzhuo@shu.edu.cn, gaoyilin@shu.edu.cn,
    maomaokeai2@shu.edu.cn\\
    shiyimu@shu.edu.cn, shugong.xu@xjtlu.edu.cn\\
    \textsuperscript{*}Equal contribution.
    \textsuperscript{\dag}Corresponding author.
}

\makeatletter
\g@addto@macro\@maketitle{%
  \par
  \begin{minipage}{\textwidth}
    \centering
    \includegraphics[width=0.95\textwidth]{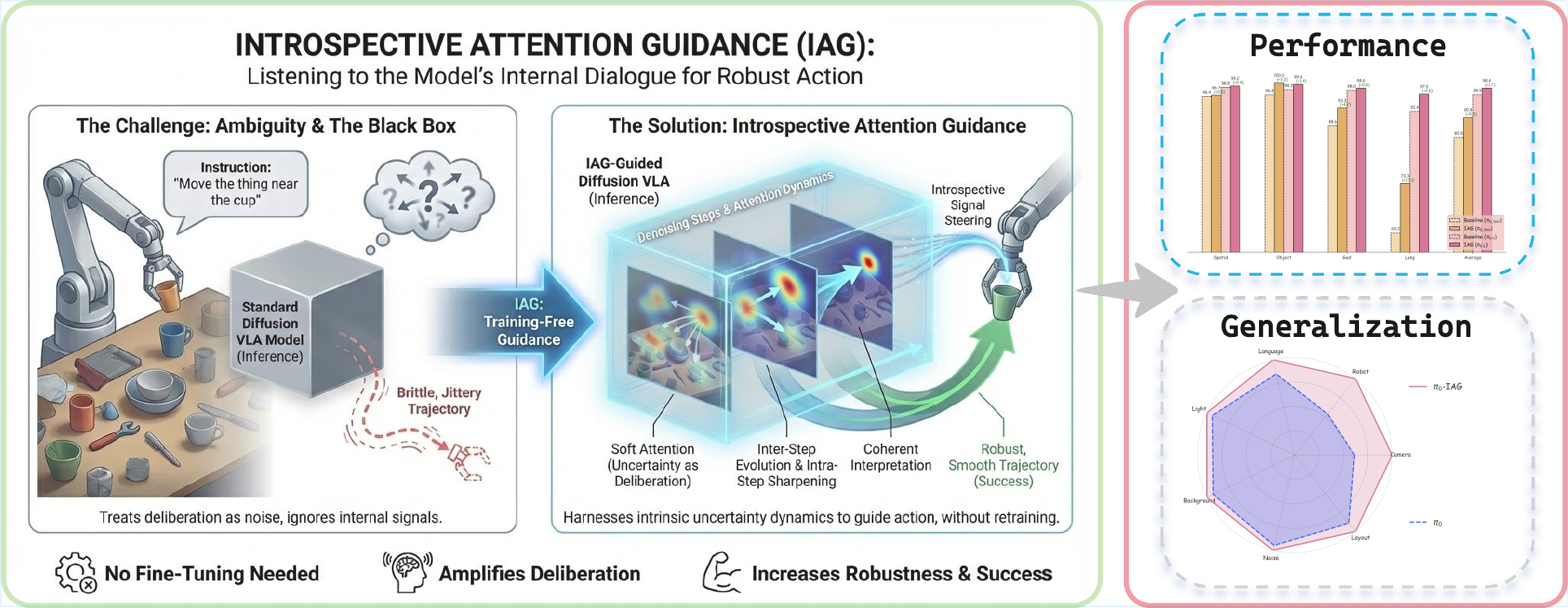}
    \captionof{figure}{
      \textbf{Overview of Introspective Attention Guidance (IAG).}
      IAG constructs differentiable guidance energies from the
      intrinsic attention distributions of a frozen VLA policy
      and applies their gradients during action generation without
      retraining the underlying model.
    }
    \label{fig:teaser}
    \vspace{0.8em}
  \end{minipage}
  \par
}
\makeatother

\begin{document}

\maketitle

\begin{abstract}
Pre-trained vision-language-action (VLA) models contain rich deliberative signals, yet standard inference overlooks the dynamic attention patterns that reflect their internal cross-modal reasoning process. We propose Introspective Attention Guidance (IAG), a training-free inference-time approach that unlocks these latent signals by transforming attention uncertainty into structured guidance for action refinement. We extensively evaluate IAG across diverse VLA architectures,
including autoregressive and diffusion-based models, on 19 simulated and real-world robotic tasks. Crucially, both quantitative and qualitative analyses demonstrate that the improvements arise from enhanced language-action grounding enabled by IAG, rather than generic inference-time regularization. Our code is publicly available at \url{https://github.com/Victor287-gif/IAG}.
\end{abstract}
\nocite{gao2026unika,gao2026visualbridge,gao2025interaction,gao2025uniepm,gao2024unifiedlpdr,gao2023groupplate}
\section{Introduction}

\begin{quote}
\begin{minipage}{\linewidth}
\itshape
``The ability to be in uncertainty without reaching for an
answer---that is the highest form of intelligence.''
\par\smallskip
\raggedleft
--- John Keats
\end{minipage}
\end{quote}

Human reasoning is inherently dynamic~\cite{klein1998sources}. Faced with ambiguous instructions or partial observations, humans do not immediately commit to a single interpretation; instead, they deliberate---shifting attention and simulating outcomes---to reason through uncertainty. This capacity underpins robust embodied intelligence.

Modern pre-trained vision-language-action (VLA) models~\cite{pi0.5, openvla-oft, srpo, mixturehorizonsactionchunking, din2025vision} exhibit evolving attention patterns during action generation~\cite{yang2025efficientvla, wang2025vla-adapter, song2025reconvla}. Whether refining actions in diffusion models or predicting tokens in autoregressive architectures, the model's cross-attention assigns different weights to contextual cues. As generation progresses, these distributions may become more concentrated, providing a potential signal for refining the interaction between visual observations, language instructions, and action representations.

Ideal reasoning should exhibit attention that converges decisively on task-relevant visual regions. However, during standard inference, because the attention signals are treated as a \textit{black box}, this concentration is often gradually lost or misdirected over the course of generation. As a result, policies become brittle under real-world ambiguity. In representative failure cases, policies may exhibit highly concentrated yet semantically misaligned attention, fixating on salient visual distractors rather than instruction-relevant targets. Such early misalignment propagates through the generation process, causing final actions to be confidently wrong rather than merely uncertain.

\textbf{This reveals an underused opportunity: internal attention dynamics provide signals that can be explicitly leveraged to refine action generation.} Rather than assuming robust performance requires more data or auxiliary training, we hypothesize that the necessary guidance signals are already embedded in the model’s inference dynamics. To this end, we introduce \textbf{Introspective Attention Guidance (IAG)}, a training-free inference-time mechanism that treats the Transformer’s attention evolution as a self-contained source of guidance. 

IAG leverages two complementary attention signals:
(1) an \emph{intra-step} discrepancy between the model's current attention and a detached sharpened target, which encourages attention concentration; and
(2) an \emph{inter-step} discrepancy between the current attention and the previous-step sharpened target, which suppresses abrupt and inconsistent drift.
Since the reference target is progressively updated, attention can still shift smoothly throughout the generation process and gradually stabilize on newly emerging task-relevant regions.
By jointly leveraging these two signals, IAG guides action generation toward more concentrated and cross-step-consistent attention patterns.

Our core contributions are threefold:
\begin{enumerate}
    \item We propose \textbf{Introspective Attention Guidance (IAG)}, a novel, training-free inference framework that leverages intrinsic \emph{intra-step} and \emph{inter-step} attention dynamics as a self-supervised signal for action refinement.
    
    \item We evaluate IAG across autoregressive and diffusion-based VLA architectures on \textbf{19 simulated and real-world robotic tasks}, including a real-world closed-loop SO-101 manipulation task. Experiments show that IAG consistently improves task success rates and execution stability.
    
    \item Our method is fully \textbf{training-free}, architecture-agnostic, and plug-and-play compatible with existing Vision-Language-Action (VLA) pipelines. Extensive experiments across multiple robotic manipulation benchmarks show consistent gains in task success rate and robustness to linguistic and perceptual ambiguity.
\end{enumerate}

Our work demonstrates that the internal attention dynamics of pre-trained VLA policies can provide useful guidance signals for action refinement, offering a way to improve inference without additional policy training.

\section{Related Work}

\subsection{Vision-Language-Action Models}
Recent advances in vision-language models (VLMs)\cite{chowa2026language} have catalyzed the emergence of Vision-Language-Action (VLA) frameworks that unify visual perception, language understanding, and physical action execution for embodied intelligence~\cite{kim2024openvla, li2024cogact, belkhale2024rt, pi0-fast}. 
These models typically employ transformer-based architectures, where visual and linguistic inputs are fused into a shared latent space, and actions are generated via cross-attention mechanisms~\cite{li2023roboflamingo}. Notable examples include OpenVLA~\cite{kim2024openvla}, which achieves strong zero-shot generalization across robotic tasks, and CogACT~\cite{li2024cogact}, which adopts a diffusion-based decoder to optimize continuous action trajectories.
Diffusion models, in particular, have shown significant promise in sequential decision-making by iteratively denoising action sequences from noise~\cite{chi2025diffusion, pi0, pi0.5}.
Furthermore, $\pi_{0.6}$~\cite{pi0.6} demonstrates strong out-of-the-box performance on diverse real-world tasks, highlighting the growing maturity of general-purpose VLA systems.   

However, despite their success, many diffusion-based VLA methods do not explicitly exploit the temporal evolution of internal attention across denoising steps. Our work uses these attention dynamics as a signal to regularize action generation, refining actions during inference and improving policy performance.

\subsection{Inference-Time Action Correction}

Existing robotic systems improve action generation at inference time through different correction signals, intervention points, and auxiliary components. ACG~\cite{acg} constructs a contrastive guidance direction by perturbing self-attention communication among action tokens, encouraging the generated trajectory to move away from temporally incoherent actions. In contrast, IAG directly defines differentiable energies over the native attention distributions of a frozen policy and backpropagates them to the current action representation, encouraging intra-step attention concentration and cross-step consistency.

Other approaches introduce correction at a broader system level. Cognitive-inspired systems such as RFST~\cite{rfst} route instructions between fast and slow processing pathways, while Agentic Robot~\cite{agentic} coordinates dedicated reasoning, execution, and verification components for long-horizon manipulation. Hierarchical refinement methods such as H-GAR~\cite{hgar} further improve coarse actions using synthesized intermediate observations and a dedicated action refiner. These methods share the general objective of correcting or refining robotic actions during inference, but differ in the source of the correction signal, where it enters the control pipeline, and the required auxiliary components. IAG operates within the original action-generation process, using attention-derived energies and inference-time gradients without training an auxiliary planner,verifier, world model, or refinement network.

\section{Method}

\begin{figure*}[htb]
\centering
\includegraphics[width=0.95\textwidth]{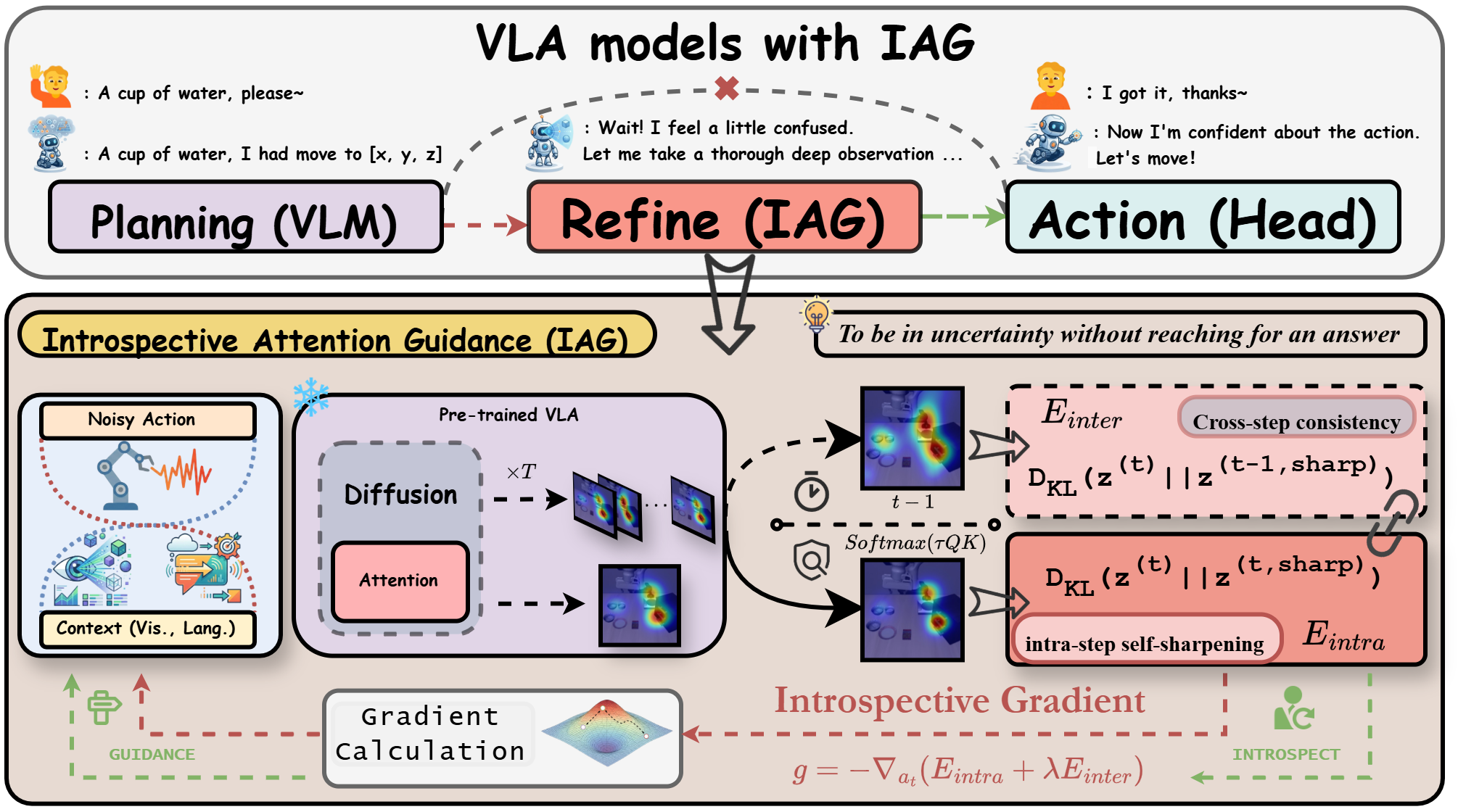}
\caption{
    \textbf{Overview of the IAG Inference Mechanism.} We intervene in the standard generation process by optimizing an introspective energy function $E_{\text{total}}$. The method computes a ``Guidance Gradient'' on the action embeddings $\mathbf{a}_t$ that jointly promotes \emph{intra-step self-sharpening} through $E_{\text{intra}}$ and preserves \emph{cross-step consistency} through $E_{\text{inter}}$. This guides action refinement by encouraging more concentrated and cross-step-consistent attention. Crucially, our adaptive heuristic dynamically regulates the guidance strength, allowing the model to refine its generated actions entirely without auxiliary networks, fine-tuning, or manual hyperparameter search.
}
\label{fig:pipeline}
\end{figure*}

We frame robust action generation as an inference process that leverages the model’s internal reasoning dynamics. \textbf{Introspective Attention Guidance (IAG)} treats model's attention as observable traces of latent deliberation. At inference time, IAG optimizes an energy function over these attention dynamics to guide the latent trajectory, forcing the model's generation to follow the principles of \textbf{attentional commitment}, which reinforces its current focus, and \textbf{trajectory continuity}, which prevents abrupt deviations across generation steps.

\subsection{Preliminaries}
\label{sec:theory}

Consider a Vision-Language-Action (VLA) model that generates actions $\mathbf{a}$ conditioned on observation $\mathbf{o} = (\mathbf{x}, \mathbf{y})$, where $\mathbf{x}$ is the image and $\mathbf{y}$ the language instruction. In diffusion-based VLA models, action generation proceeds by iteratively denoising a latent action representation $\mathbf{a}_t$ at step $t$ (analogous latent refinement can also be applied to autoregressive continuous representations). The model's internal state includes a set of attention $\mathcal{Z}_t=\{z_h^{(t)}\}_{h\in\mathcal{I}}$, where $\mathcal{I}$ denotes the set of selected attention heads.

Standard diffusion sampling follows the score estimate $\nabla_{\mathbf{a}_t} \log p_t(\mathbf{a}_t | \mathbf{o})$. However, this ignores whether the underlying attention dynamics reflect coherent reasoning. We posit that a robust action should emerge from attention patterns that are (i) low-entropy (certainty) and (ii) consistent across adjacent steps, while still allowing gradual
relocation as new task-relevant evidence emerges.

To encourage these properties, we introduce a differentiable energy
potential $E_{\text{total}}(\mathbf{a}_t; \mathcal{Z}_t)$ that modifies
the score update:
\begin{equation}
    \mathbf{a}_{t+1} \leftarrow \mathbf{a}_t + \eta \left( \nabla_{\mathbf{a}_t} \log p_t(\mathbf{a}_t | \mathbf{o}) - \gamma \nabla_{\mathbf{a}_t} E_{\text{total}}(\mathbf{a}_t; \mathcal{Z}_t) \right),
    \label{eq:score_update}
\end{equation}
where $\gamma > 0$ controls the guidance strength. Critically, $E_{\text{total}}$ is computed solely from the pre-trained model's intrinsic attention outputs and requires no re-training.

\subsection{Energy Potential I: Intra-Step Self-Sharpening}
\label{sec:intra_step}

The first component of our energy function addresses \textit{ambiguity}. In high-stakes scenarios, valid actions typically correlate with decisive attention patterns (e.g., focusing strictly on the target object handle), whereas distinct modes of failure often manifest as diffuse, high-entropy attention.

We formalize this using the concept of \textbf{Shannon Entropy}, seeking actions that minimize the entropy $\mathcal{H}(\mathcal{Z}_t)$.
However, directly minimizing entropy can be numerically unstable. Instead, we employ a \textit{distillation-based proxy} at inference time. 
For each attention head $h$ at the output layer, denote the pre-softmax logits as 
\begin{equation}
L_{h}^{(t)} = \frac{Q_{h}^{(t)} (K_{h}^{(t)})^\top}{\sqrt{d}},
\label{eq:logits}
\end{equation}
computed from queries $Q_{h}^{(t)}$ (derived from $\mathbf{a}_t$) and keys $K_{h}^{(t)}$ (from vision/language context). The model’s native attention is $z_{h}^{(t)} = \mathrm{Softmax}(L_{h}^{(t)})$.

Rather than applying temperature scaling to the output distribution---which would break compatibility with the model’s probabilistic semantics---we sharpen attention \emph{at the logit level}. Using an inverse temperature $\tau > 1$, we define a target distribution that emphasizes confident alignments while preserving normalization:
\begin{equation}
    \bar{z}_{h}^{(t,\mathrm{sharp})}
    =
    \operatorname{sg}\!\left[
        \operatorname{Softmax}\!\left(
            \tau L_h^{(t)}
        \right)
    \right],
    \label{eq:sharp_softmax}
\end{equation}
where $\operatorname{sg}[\cdot]$ denotes the stop-gradient operator.

This ensures the sharpened distribution remains a valid probability simplex and aligns with the model’s original attention computation path, enabling stable gradient-based guidance. We then calculate the KL divergence between this target and the current attention:
\begin{equation}
    E_{\text{intra}}(\mathbf{a}_t)
    =
    \frac{1}{|\mathcal{I}|}
    \sum_{h\in\mathcal{I}}
    D_{\text{KL}}\!\left(
        z_h^{(t)}
        \,\middle\|\,
        \bar{z}_{h}^{(t,\mathrm{sharp})}
    \right).
    \label{eq:energy_intra}
\end{equation}
Under the detached-target construction, with $\tau>1$ treated as
constant during each guidance step, the gradient of the intra-step
energy is positively proportional to the gradient of the mean attention
entropy:
\begin{equation}
    \nabla_{\mathbf{a}_t} E_{\text{intra}}
    =
    (\tau-1)
    \nabla_{\mathbf{a}_t}
    \overline{\mathcal{H}}_{\text{attn}},
    \label{eq:intra_entropy_relation}
\end{equation}
where
$\overline{\mathcal{H}}_{\text{attn}}
=
|\mathcal{I}|^{-1}
\sum_{h\in\mathcal{I}}\mathcal{H}(z_h^{(t)})$.
As formally proved in Proposition~\ref{pro:intra=entropy}, descending $E_{\text{intra}}$ locally decreases attention entropy and promotes more concentrated cross-modal alignment.

\subsection{Energy Potential II: Cross-Step Consistency}
\label{sec:inter_step}
The second component addresses abrupt and inconsistent attention drift
across successive generation steps. Although attention may gradually
relocate as the action representation is refined, sudden shifts toward
unrelated regions can disrupt cross-modal grounding and lead to
temporally incoherent actions.

We therefore define the inter-step energy $E_{\text{inter}}$ as the
divergence between the current attention and the detached sharpened
target cached from the previous step. This cross-step reference
stabilizes attention evolution without freezing it, since the target
is progressively updated throughout generation.

Let $\bar{z}_{h}^{(t-1,\mathrm{sharp})}$ denote the detached sharpened
attention target cached from the previous generation step.We then define:
\begin{equation}
    E_{\text{inter}}(\mathbf{a}_t)
    =
    \frac{1}{|\mathcal{I}|}
    \sum_{h\in\mathcal{I}}
    D_{\text{KL}}\!\left(
        z_h^{(t)}
        \,\middle\|\,
        \bar{z}_{h}^{(t-1,\mathrm{sharp})}
    \right).
    \label{eq:energy_inter}
\end{equation}
For a sufficiently small guidance step, descending
$E_{\text{inter}}$ locally decreases the divergence to the previous-step
sharpened target, thereby suppressing abrupt cross-step attention drift.
Because the reference target is updated at each generation step,
attention can still relocate gradually toward newly emerging
task-relevant regions. 

As established in Proposition~\ref{pro:Full-Guidance Entropy Descent},
under the stated gradient-alignment condition, there exists a nonzero
local step-size interval in which the combined guidance decreases
attention entropy while regularizing cross-step divergence. This result
provides a theoretical interpretation of IAG's transition from
hesitation to decision: the model's internal grounding becomes
progressively more focused and decisive, while the generated action
trajectory remains stable and coherent across successive refinement
steps.

\subsection{Adaptive Introspective Attention Guidance}
\label{sec:iag_algorithm}

To avoid over-reliance on manual hyperparameter tuning in inference-time intervention methods, we propose an adaptive heuristic that dynamically regulates the guidance process via three on-the-fly mechanisms: (1) \textit{Adaptive Temperature} ($\tau_{\text{auto}}$) adjusts the sharpening strength based on the initial attention entropy; (2) \textit{Dynamic Trigger} activates the guidance gradient only when significant attention drift is detected; and (3) \textit{Gradient Gain Balancing} ($\gamma_{\text{auto}}$) automatically rescales the guidance magnitude to prevent overcorrection.

Since $E_{\text{total}}$ is fully differentiable with respect to $\mathbf{a}_t$ through the frozen Transformer, IAG\_Adapt serves as a zero-shot, \textbf{plug-and-play} refinement module that requires no training. Algorithm details are provided in Algorithm details are provided in Appendix~\ref{app:adaptive_iag}, Algorithm~\ref{alg:adaptive_iag}.
\section{Experiments}
\subsection{Experimental Setup}
\label{sec:exp_setup}

To comprehensively validate the breadth and architecture-agnostic applicability of IAG, we evaluate across \textbf{19 diverse simulated and real-world robotic tasks}, spanning the LIBERO benchmark~\citep{liu2023libero}, the LIBERO-PLUS robustness suite~\citep{libero-plus}, three closed-loop execution benchmarks (MetaWorld-MT50~\cite{yu2020metaworld}, IsaacLab-Arena~\cite{isaaclabarena2025,mittal2025isaaclab}, and RoboTwin~\cite{chen2025robotwin2}), real-world DROID~\cite{khazatsky2024droid} open-loop evaluations, and closed-loop manipulation experiments on the SO101 robotic platform.

\textbf{IAG itself requires no additional training} and operates entirely at inference time. We evaluate publicly released diffusion-based models ($\pi_0$~\citep{pi0} and $\pi_{0.5}$~\citep{pi0.5}) and an autoregressive model ($\pi^{\text{fast}}_0$~\citep{pi0-fast}). For SO101, the public checkpoint requires adaptation to our robot configuration and target task; we therefore compare the same adapted $\pi_{0.5}$-Base checkpoint with and without IAG. Unless otherwise specified, core evaluations use the same fixed, task-agnostic \textbf{IAG\_Adapt} heuristic without per-task tuning.

IAG introduces three inference-time hyperparameters: (1) a weight $\lambda$ that balances the intra-step and inter-step guidance signals, (2) a temperature $\tau$ that controls the sharpening strength of the attention distribution, and (3) a temporal window size $N$ that specifies how many previous generation steps are used to construct the inter-step consistency term. We provide detailed ablation and sensitivity experiments in \cref{sec:ablation_hyper} to evaluate the robustness of IAG with respect to these settings.

\begin{table*}[t]
    \centering
    \caption{Success Rate (\%) on LIBERO. * indicates $\pi^{fast}_0$-IAG is an autoregressive baseline (using only intra-step guidance due to discrete temporal generation properties). IAG consistently enhances both VLA paradigms without any training.}
    \label{tab:main_table}
    \resizebox{1.0\linewidth}{!}{
        \begin{tabular}{lcccccc}\toprule
            \textbf{Model (Architecture)} & \textbf{Inputs} & \textbf{Spatial} & \textbf{Object} & \textbf{Goal} & \textbf{Long} & \textbf{Avg} \\\midrule
            OpenVLA \cite{kim2024openvla} & T+I & 84.7 & 88.4 & 79.2 & 53.7 & 76.5 \\
            UniVLA \citep{univla} & T+I & 96.5 & 96.8 & 95.6 & 92.0 & 95.2 \\
            3D-CAVLA \citep{bhat20253d} & T+W+P+D+I & 98.2 & 99.8 & 98.2 & 96.1 & 98.1 \\
            \midrule
            $\pi^{fast}_0$ (Autoregressive) \citep{pi0-fast} & T+W+P+I & 96.4 & 96.8 & 88.6 & 60.2 & 85.5 \\
            \rowcolor{gray!15} $\pi^{fast}_0$\textbf{-IAG}* & T+W+P+I & 96.7\textcolor{green}{\scriptsize $\uparrow\!0.3$} & \textbf{100.0}\textcolor{green}{\scriptsize $\uparrow\!3.2$} & 93.3\textcolor{green}{\scriptsize $\uparrow\!4.7$} & 73.3\textcolor{green}{\scriptsize $\uparrow\!13.1$} & 90.8\textcolor{green}{\scriptsize $\uparrow\!5.3$} \\
            \midrule
            $\pi_0$ (Diffusion) \citep{pi0} & T+W+P+I & 96.8 & 98.8 & 95.8 & 85.2 & 94.2 \\
            \rowcolor{gray!15} $\pi_0$\textbf{-IAG} & T+W+P+I & 97.2\textcolor{green}{\scriptsize $\uparrow\!0.4$} & 99.0\textcolor{green}{\scriptsize $\uparrow\!0.2$} & 96.4\textcolor{green}{\scriptsize $\uparrow\!0.6$} & 86.6\textcolor{green}{\scriptsize $\uparrow\!1.4$} & 94.8\textcolor{green}{\scriptsize $\uparrow\!0.6$} \\
            \midrule
            $\pi_{0.5}$ (Diffusion) \citep{pi0.5} & T+W+P+I & 98.8 & 98.2 & 98.0 & 92.4 & 96.9 \\
            \rowcolor{gray!15} $\pi_{0.5}$\textbf{-IAG } & T+W+P+I & \textbf{99.0}\textcolor{green}{\scriptsize $\uparrow\!0.2$} & 99.2\textcolor{green}{\scriptsize $\uparrow\!1.0$} & \textbf{98.4}\textcolor{green}{\scriptsize $\uparrow\!0.4$} & \textbf{96.8}\textcolor{green}{\scriptsize $\uparrow\!4.4$} & \textbf{98.4}\textcolor{green}{\scriptsize $\uparrow\!1.5$} \\
        \bottomrule
        \end{tabular}
    }
\end{table*}

\subsection{Broad Applicability: Autoregressive \& Diffusion}
\label{sec:main_results_libero}

\Cref{tab:main_table} demonstrates IAG's universal efficacy across generating architectures. For the state-of-the-art diffusion model $\pi_{0.5}$, our fixed, task-agnostic \textbf{IAG\_Adapt} heuristic achieves \textbf{98.4\%} average success, surpassing computationally heavy methods like 3D-CAVLA. Crucially, the gains are most pronounced on temporally extended tasks (\texttt{Long}: $+4.4\%$), suggesting that introspective guidance can improve stability in long-horizon reasoning. 

Equally important, IAG seamlessly transfers to the autoregressive $\pi^{fast}_0$. Despite only utilizing intra-step guidance (as AR lacks parallel denoising steps), it yields a massive $+13.1\%$ improvement on \texttt{Long} tasks. This indicates that attention-derived inference signals can benefit both tested VLA paradigms.

\subsection{Ablation \& Adaptive Efficacy}
\label{sec:ablation_gc}

\Cref{tab:ablation} disentangles our energy components. \textit{Intra-step} sharpening enhances local fidelity (+0.9\% Avg), while \textit{Inter-step} temporal divergence effectively curbs conceptual drift (+1.2\% Avg). Their synergistic combination (Full IAG) achieves 98.6\%. Notably, our lightweight \textbf{IAG\_Adapt} heuristic---which dynamically scales guidance on the fly---recovers $>99\%$ of the hand-tuned performance (98.4\% vs 98.6\%), establishing IAG as a truly plug-and-play solution. Extensive hyperparameter sensitivity curves are provided in \cref{sec:ablation_hyper}.

\begin{table}[htbp]
\centering
\caption{Ablation of IAG mechanisms on $\pi_{0.5}$. Results are reported as mean success rate (\%) $\pm$ standard deviation. IAG$_{\mathrm{Adapt}}$ nearly matches the heavily hand-tuned Full IAG.}
\label{tab:ablation}
\resizebox{\linewidth}{!}{
\begin{tabular}{lcccc}
\toprule
\textbf{Setting}
& \textbf{Spatial}
& \textbf{Object}
& \textbf{Long}
& \textbf{Avg} \\
\midrule

$\pi_{0.5}$ (Base)
& $98.8 \pm 0.6$
& $98.2 \pm 0.4$
& $92.4 \pm 0.6$
& $96.9 \pm 0.5$ \\

\midrule

+ Intra-step
& $99.0 \pm 0.4$
& $99.4 \pm 0.4$
& $94.6 \pm 0.6$
& $97.8 \pm 0.6$ \\

+ Inter-step
& $98.8 \pm 0.4$
& $99.0 \pm 0.2$
& $96.3 \pm 0.5$
& $98.1 \pm 0.2$ \\

\midrule

\textbf{Full IAG (Hand-tuned)}
& $\mathbf{99.2 \pm 0.2}$
& $\mathbf{99.6 \pm 0.2}$
& $\mathbf{97.0 \pm 0.2}$
& $\mathbf{98.6 \pm 0.2}$ \\

\rowcolor{gray!15}
\textbf{IAG\_Adapt (Task-agnostic)}
& $99.0 \pm 0.2$
& $99.2 \pm 0.2$
& $96.8 \pm 0.4$
& $98.4 \pm 0.2$ \\

\bottomrule
\end{tabular}
}
\end{table}

\subsection{Comparison with Test-Time Regularization Baselines}
\label{sec:regularization_baselines}

\begin{figure}[htbp]
    \centering
    \includegraphics[width=0.9\linewidth]{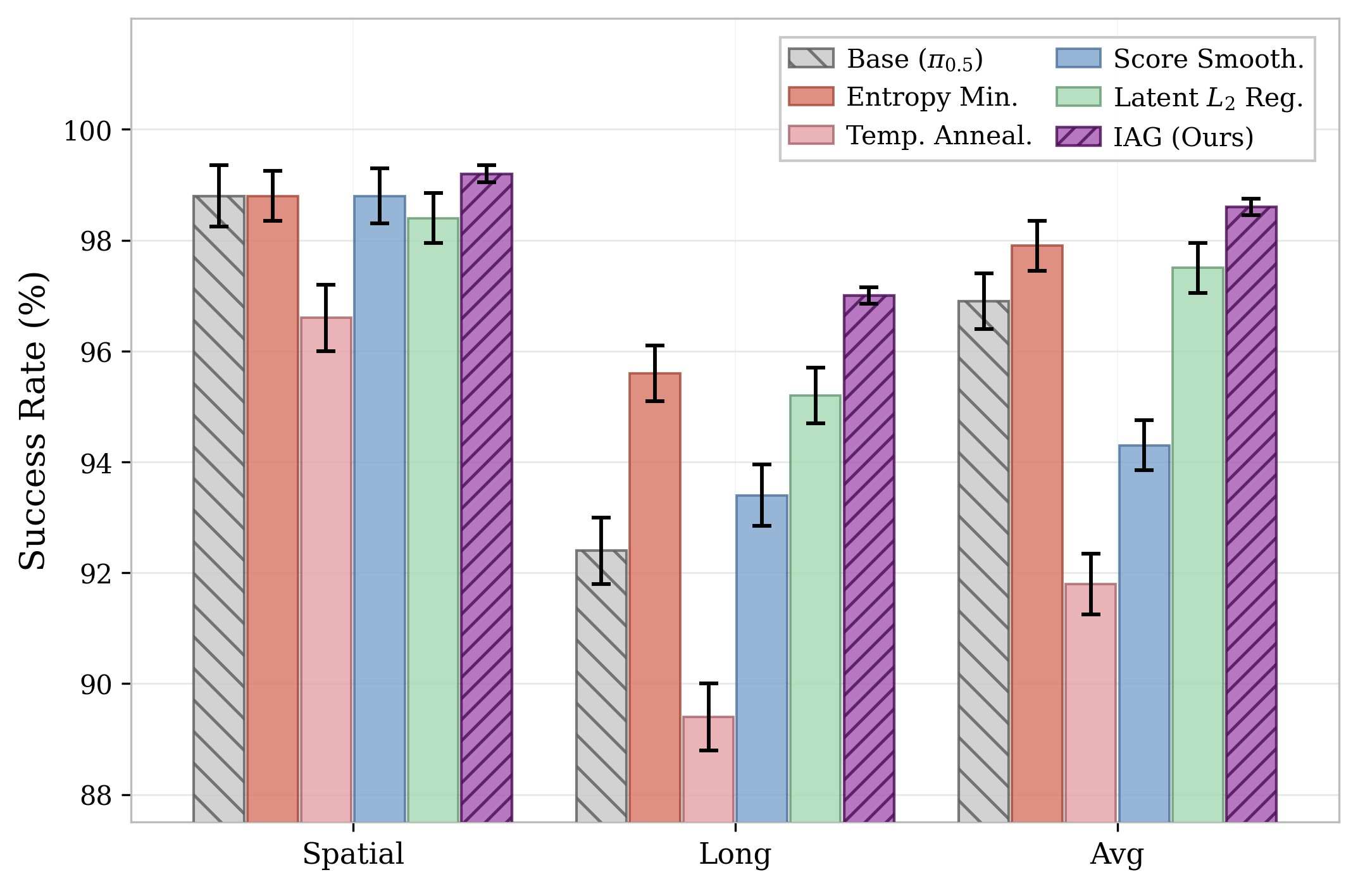}
    \caption{Success Rate (\%) against regularization baselines on LIBERO (based on $\pi_{0.5}$). IAG's structured dynamics consistently outperform generic smoothing.}
    \label{fig:regularization}
\end{figure}

To directly address whether our gains stem from structured cross-modal grounding or merely generic test-time smoothing, we benchmark IAG against four inference-time regularization alternatives (\Cref{fig:regularization}). 

Direct entropy minimization slightly helps (97.9\%) but fails on complex \texttt{Long} tasks, as simply forcing sharp attention without temporal coherence causes premature commitment. Generic action-space stabilization (Latent $L_2$) also underperforms IAG. Crucially, temperature annealing without KL-based gradient correction \emph{degrades} performance severely (91.8\%), as it blindly amplifies early visual biases. These comparisons suggest that IAG's gains are not explained
solely by the tested generic smoothing and regularization alternatives.

\vspace{-8pt}

\subsection{Extensive Robustness on LIBERO-PLUS}
\label{sec:main_results_plus}

To rigorously assess generalization under realistic environmental and task variations, we evaluate on the \textbf{LIBERO-PLUS} benchmark~\cite{libero-plus}, which introduces seven perturbation dimensions critical for real-world deployment. 

\begin{table*}[t]
    \centering
    \caption{Robustness Evaluation on LIBERO-PLUS across seven perturbation dimensions. Our zero-training method $\pi_0$-IAG consistently outperforms its base model ($\pi_0$) and effectively bridges the gap with heavily supervised methods. Largest gains are observed under Language and Camera shifts.}
    \label{tab:plus_table}
    \resizebox{0.98\linewidth}{!}{
        \begin{tabular}{lcccccccc}
        \toprule
        \textbf{Model} & \multicolumn{7}{c}{\textbf{Perturbation Dimensions}} & \textbf{AVG} \\
        \cmidrule(lr){2-8}
        & Camera & Robot-Init & Language & Light & Background & Noise & Layout & \\
        \midrule
        \rowcolor{gray!15} 
        \multicolumn{9}{c}{\textit{Zero-Shot (No fine-tuning on perturbations)}} \\
        \midrule
         $\pi_0$ (Base) & 13.8 & 6.0 & 58.8 & 85.0 & 81.4 & 79.0 & 68.9 & 53.6 \\
        $\pi^{fast}_0$ & 65.1 & 21.6 & 61.0 & 73.2 & 73.2 & 74.4 & 68.8 & 61.6 \\
        UniVLA~\cite{univla} & 1.8 & 46.2 & 69.6 & 69.0 & 81.0 & 21.2 & 31.9 & 42.9 \\
        WorldVLA~\cite{cen2025worldvla} & 0.1 & 27.9 & 41.6 & 43.7 & 17.1 & 10.9 & 38.0 & 25.0 \\
        OpenVLA~\cite{kim2024openvla} & 0.8 & 3.5 & 23.0 & 8.1 & 34.8 & 15.2 & 28.5 & 15.6 \\
        NORA-long~\cite{nora} & 2.2 & 37.0 & 65.1 & 45.7 & 58.6 & 12.8 & 62.1 & 39.0 \\
        \midrule
        \textbf{$\pi_0$-IAG (Ours)} & 
        22.5\textcolor{green}{\scriptsize $\uparrow\!8.7$} & 
        11.1 \textcolor{green}{\scriptsize $\uparrow\!5.1$} & 
        69.0 \textcolor{green}{\scriptsize $\uparrow\!10.2$} & 
        90.7 \textcolor{green}{\scriptsize $\uparrow\!5.7$} & 
        87.7 \textcolor{green}{\scriptsize $\uparrow\!6.3$} & 
        83.1 \textcolor{green}{\scriptsize $\uparrow\!4.1$} & 
        77.3 \textcolor{green}{\scriptsize $\uparrow\!8.4$} & 
        \textbf{60.6} \textcolor{green}{\scriptsize $\uparrow\!7.0$}\\
        \bottomrule
        \end{tabular}
    }
\end{table*}

As shown in \cref{tab:plus_table}, $\pi_0$-IAG consistently improves over its base model $\pi_0$ across all dimensions, yielding a \textbf{+9.5 absolute increase} in average success rate. Strikingly, the largest improvements occur under \emph{Language} ($+10.2$) and \emph{Camera} ($+8.7$) shifts. These gains are consistent with improved robustness of cross-modal alignment under visual and linguistic shifts: when visual or linguistic cues deviate from the training distribution, attention-derived guidance may help the policy maintain task-relevant cross-modal alignment during action generation. Furthermore, in \emph{Robot-Init} configurations, $\pi_0$-IAG nearly doubles the success rate (6.0 $\rightarrow$ 11.1), indicating improved robustness to variations in robot initialization.

\subsection{Real-World Validation}
\label{sec:real_world_validation}

Although LIBERO-PLUS provides a systematic evaluation of robustness under diverse environmental perturbations, simulation environments cannot fully capture the perception uncertainty, action instability, and physical interaction complexity encountered during real-world robot execution. Therefore, we further evaluate IAG on both real-world datasets and a physical robot platform.

\textbf{Open-loop Real-world Validation on DROID.}
We evaluate IAG on the large-scale real-world robotic manipulation dataset DROID. By comparing predicted joint trajectories against ground-truth human demonstrations, IAG consistently reduces action prediction errors, achieving 4.83\% lower MAE and 4.43\% lower RMSE on average, demonstrating that inference-time attention guidance improves the stability and smoothness of action generation. Detailed results are provided in the \cref{app:droid_visualization}.

\textbf{Closed-loop Real-robot Validation on SO101.}
To further evaluate whether IAG can improve closed-loop execution
under real-world perception and control uncertainty, we conduct
physical manipulation experiments on the SO101 robotic platform.
The task instruction is ``Pick one blue sponge and place it in the
bowl,'' and each episode has a maximum duration of 60 seconds.

We use $\pi_{0.5}$-Base as the underlying policy. The publicly
released checkpoint does not achieve reliable out-of-the-box execution
in our setup because of the mismatch between its original training
distribution and our robot configuration, camera observations, scene,
and target task. We therefore fine-tune the policy once using 65
self-collected real-robot demonstrations. Each demonstration is a
complete episode of approximately 20 seconds and contains only the
target sponge pick-and-place task. Fine-tuning is performed for
10,000 optimization steps with a batch size of 32 on an NVIDIA A800
GPU.

We select $\pi_{0.5}$ as a strong diffusion-based VLA backbone because
IAG is designed to refine task-relevant attention signals already
present in the underlying policy, rather than introduce task knowledge
that the policy has not acquired. Thus, a sufficiently capable base
policy is necessary for evaluating whether introspective attention
guidance can improve action selection and execution stability.

To isolate the effect of IAG, the Baseline and IAG settings use exactly
the same fine-tuned checkpoint. The only difference is whether IAG is
activated during inference. Both settings use the same language
instruction, camera observations, control frequency, action-chunk
length, 60-second execution horizon, initial robot configuration, and
set of sponge and bowl placements. We conduct 60 trials for each
setting, resulting in 120 physical executions in total. Baseline and
IAG trials are alternated throughout evaluation to reduce potential
temporal confounds caused by changes in lighting, hardware state, or
experimental conditions. A trial is counted as successful when the
blue sponge is inside the bowl by the end of the 60-second episode.

\begin{figure}[htbp]
    \centering
    \includegraphics[width=0.9\linewidth]
    {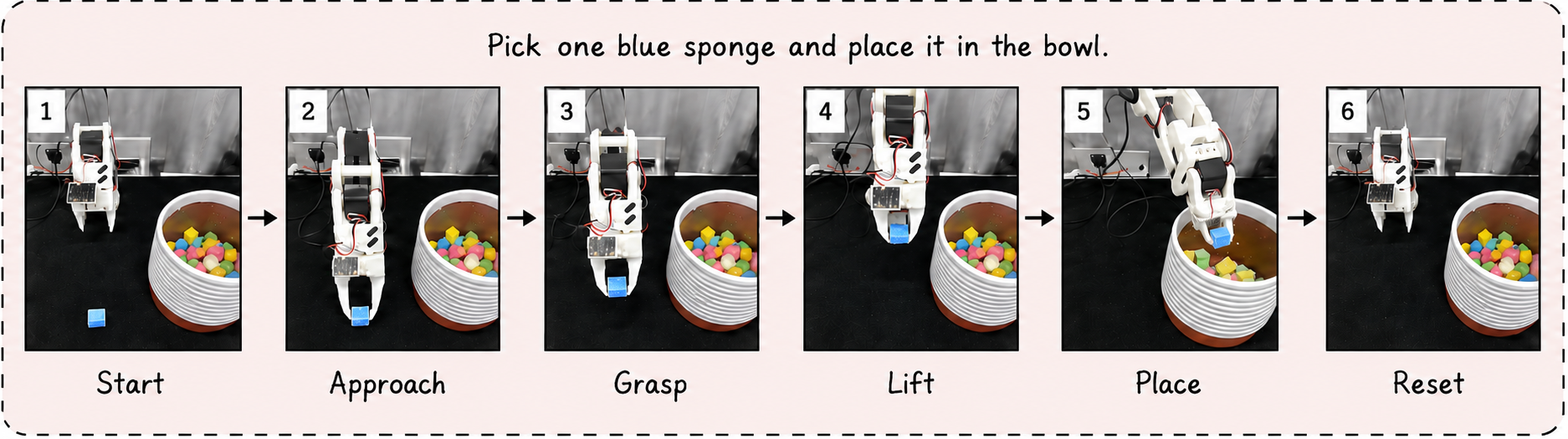}
    \caption{
        \textbf{Closed-loop real-robot manipulation on the SO101
        platform.}
        The $\pi_{0.5}$-IAG policy executes the instruction
        ``Pick one blue sponge and place it in the bowl.''
    }
    \label{fig:real}
\end{figure}

Baseline succeeds in 36/60 trials (60.0\%), compared with 51/60 (85.0\%) for IAG, an absolute improvement of 25.0 percentage points. Failures decrease from 24 to 9, a 62.5\% relative reduction. The difference is statistically significant under a two-sided Fisher's exact test ($p=0.0038$).

Qualitatively, we observe that the IAG-guided policy often exhibits a
more deliberate action-refinement process before committing to
physical motion. Compared with the Baseline, which tends to commit
more rapidly to its predicted action sequence, IAG produces more
conservative execution behavior in several trials. This observation is
consistent with IAG's objective of suppressing unstable attention drift
and refining action generation before execution. Nevertheless, we
interpret this behavior qualitatively, while the primary quantitative
evidence is the improvement in closed-loop task success.

Because IAG evaluates attention-derived energies and backpropagates
their gradients during inference, it introduces additional computation
relative to the original policy. We report the measured latency and
inference-cost breakdown in \cref{sec:inference_cost}, rather than
assuming that the overhead is negligible.

Complete real-robot execution videos for Baseline and
IAG-enhanced policies are included in the multimedia materials.

\textbf{Closed-loop Task Success.} Since MAE/RMSE do not guarantee task completion, we deploy \textbf{IAG\_Adapt} into three closed-loop execution benchmarks: MetaWorld-MT50, NVIDIA IsaacLab Arena (simulating real-world physical dynamics), and RoboTwin.

\begin{table}[htbp]
\centering
\caption{Closed-loop physical success rates. ``Best Reg.'' denotes the strongest non-IAG regularization baseline after exhaustive tuning.}
\label{tab:closed_loop_summary}
\resizebox{0.9\linewidth}{!}{
\begin{tabular}{@{}lccc@{}}
\toprule
\textbf{Benchmark} & \textbf{Base Model} & \textbf{Best Reg.} & \textbf{IAG\_Adapt} \\
\midrule
MetaWorld-MT50 & 43.8 & 48.0 & \textbf{50.8} \\
IsaacLab-Microwave & 74.0 & 72.0 & \textbf{82.0} \\
RoboTwin-Bottle & 85.94 & 84.12 & \textbf{88.86} \\
\bottomrule
\end{tabular}
}
\end{table}

As summarized in \Cref{tab:closed_loop_summary}, even when competing test-time regularization baselines are given an unfair advantage via exhaustive grid search (denoted as ``Best Reg.''), our fixed, task-agnostic IAG\_Adapt heuristic achieves the highest success rates, yielding absolute gains of 2.8\%--8.0\% over the strongest baseline. This confirms that IAG's structured use of attention dynamics fundamentally outperforms simple inference-time action smoothing.
\subsection{How IAG Reasons}
\label{sec:attention_failure}

\begin{figure}[!t]
    \centering
    \includegraphics[width=0.75\linewidth]{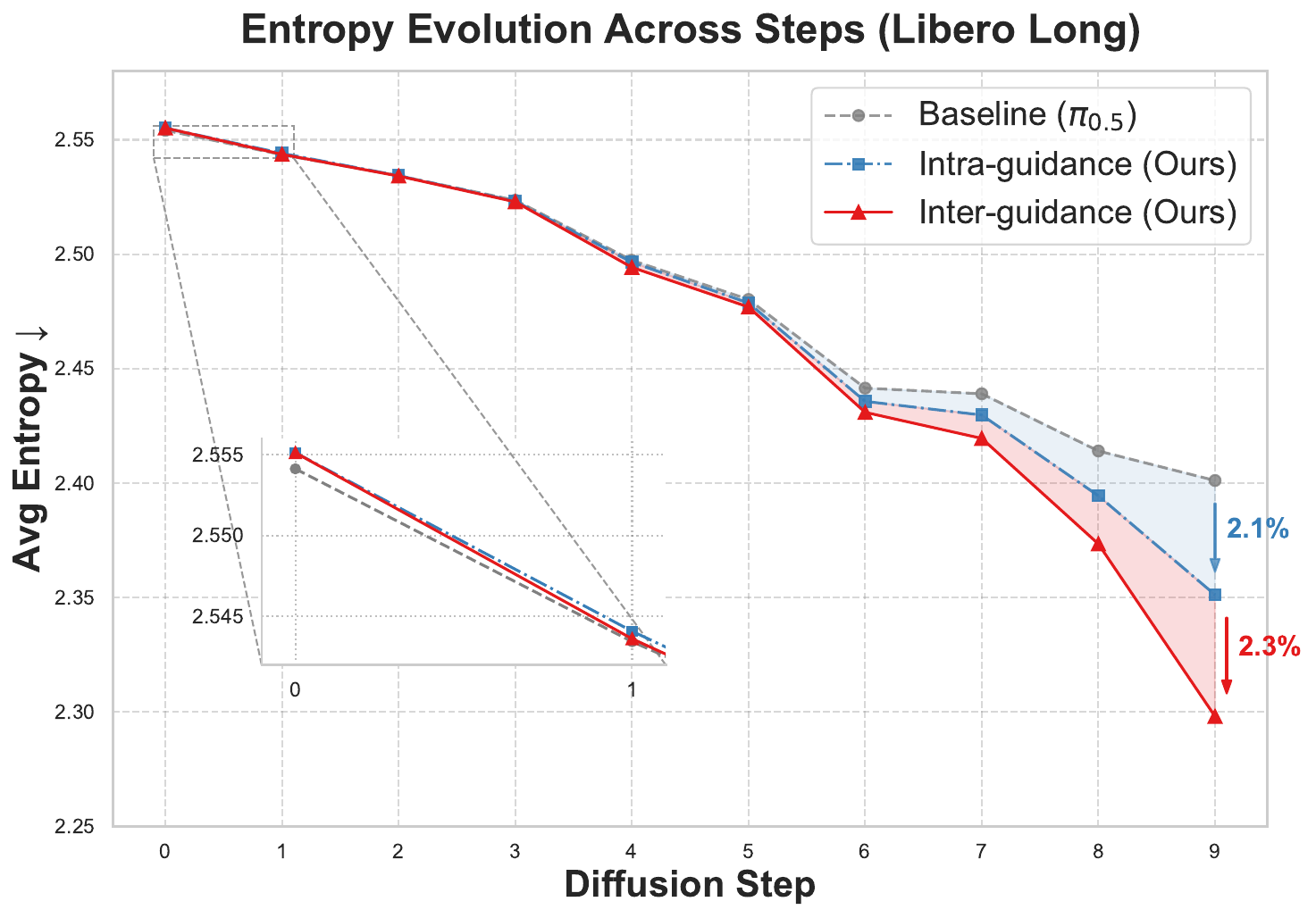}
    \caption{Attention entropy across generation steps. IAG exhibits decreasing attention entropy along the displayed generation trajectory, indicating progressively more concentrated attention.}
    \label{fig:entropy_curve}
\end{figure}

\textbf{Attention Entropy Dynamics.} \Cref{fig:entropy_curve} shows decreasing attention entropy across the displayed generation steps, consistent with the concentration encouraged by the intra-step objective. This trend illustrates how attention becomes more focused during action refinement. However, entropy measures concentration rather than target correctness; whether attention focuses on the instruction-relevant object is examined through the qualitative visualizations below.

\begin{figure}[htbp]
    \centering
    \includegraphics[width=0.9\linewidth]{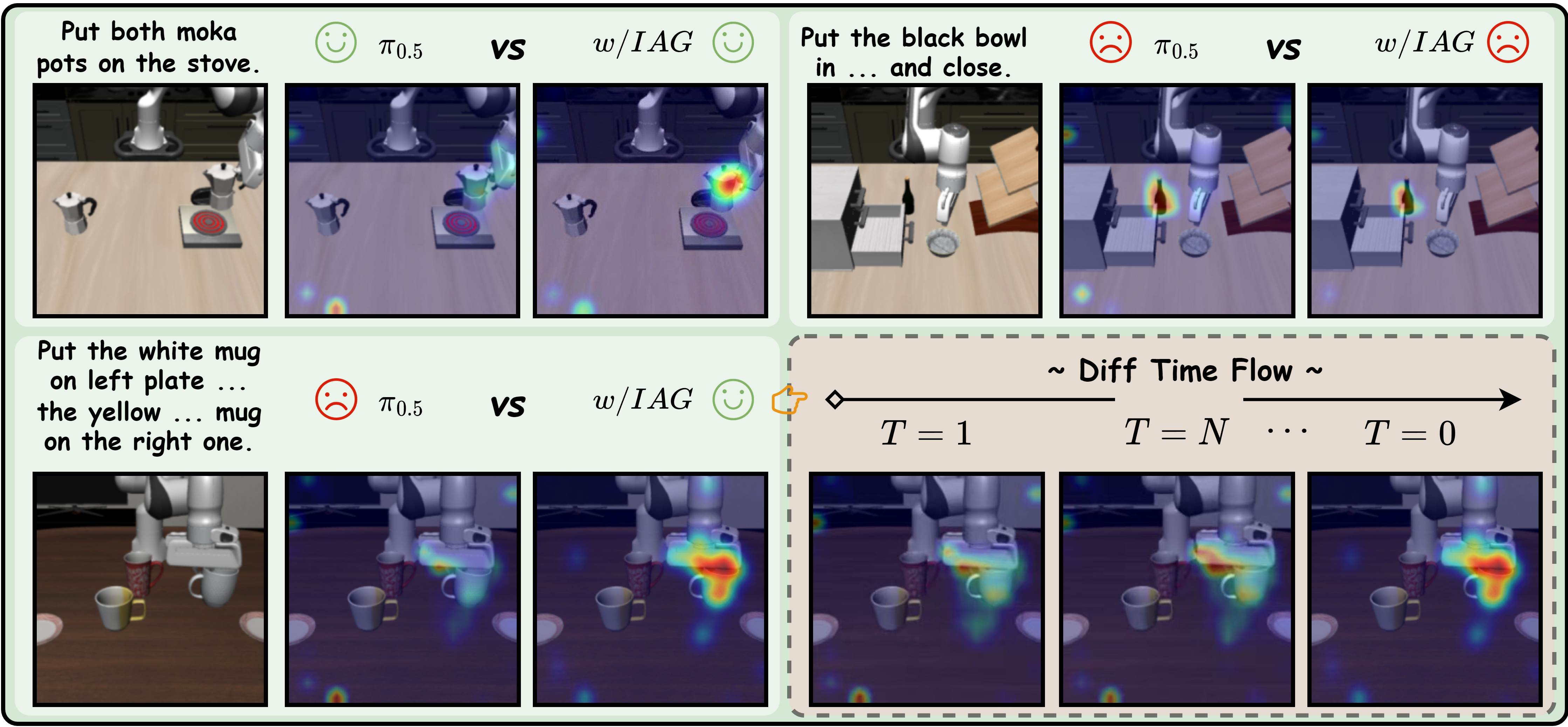} 
    \caption{\textbf{Attention Visualization.} When visual distractors mislead the base model (bottom left), IAG's inter-step mechanism successfully suppresses the noise and locks onto the instruction-relevant object.}
    \label{fig:failure}
\end{figure}

\textbf{Attention Visualization.} \Cref{fig:failure} offers qualitative evidence of semantic grounding. When facing ambiguity (e.g., multiple visually similar objects), the base model’s attention often scatters or misaligns. IAG's introspective correction actively filters this perceptual noise, suppressing distractors and sharpening focus strictly on the language-specified target as the generation progresses.

\subsection{From Attention Certainty to Action Stability}
\label{sec:trajectory_analysis}

\begin{figure}[htbp]
    \centering
    \includegraphics[width=0.8\linewidth]{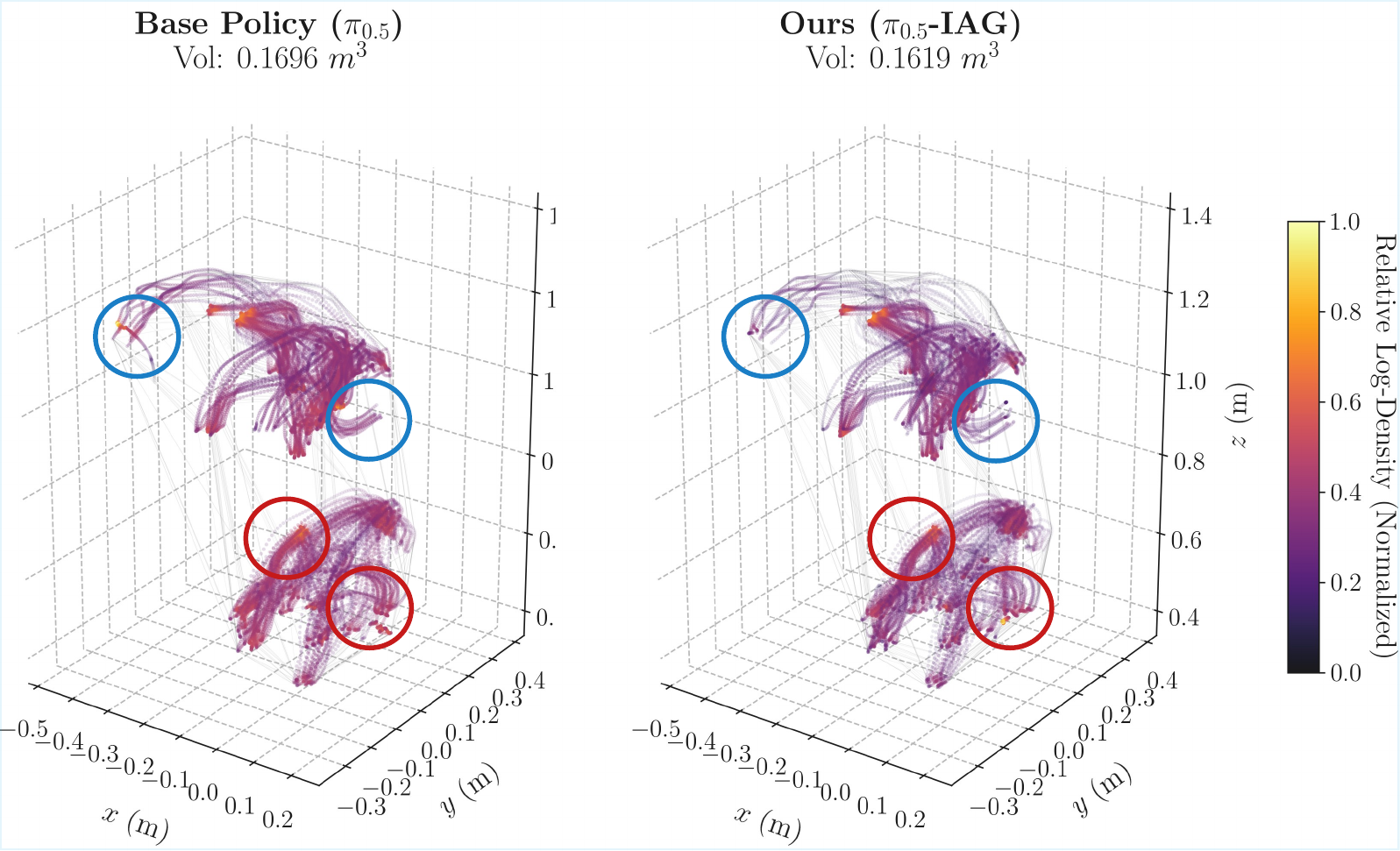}
    \caption{Action trajectories on \texttt{Libero-Long}: Base $\pi_{0.5}$ (Left) vs. $\pi_{0.5}$-IAG (Right). IAG yields \emph{structured sparsity}: intermediate reasoning steps (\textcolor{red}{red}) are tightly clustered due to stabilized attention, while terminal execution points (\textcolor{blue}{blue}) exhibit context-aware diversity.}
    \label{fig:trajectory}
\end{figure}

To understand how internal attention introspection translates into physical action, we analyze the spatial execution trajectories on the \texttt{LIBERO-Long} benchmark (\cref{fig:trajectory}).

Our method produces significantly more compact overall trajectories, reducing the convex hull volume of actions from $0.1696\,\mathrm{m}^3$ (baseline) to $0.1619\,\mathrm{m}^3$ (IAG). Crucially, this compaction induces \emph{structured sparsity}. During intermediate generation steps (highlighted in \textcolor{red}{red}), the baseline exhibits high-entropy, jittery trajectories indicative of unconfident semantic alignments. IAG effectively suppresses this exploratory noise, clustering the paths tightly as the model quickly converges on a coherent plan.

Trajectory endpoints(\textcolor{blue}{blue regions}) show greater diversity across episodes. This reflects context-sensitive adaptation enabled by confident attention sharpening. Instead of collapsing to a generic ``safe'' mean action due to uncertainty, the agent commits to precise, context-specific manipulation poses based on distinct instructions and geometries. IAG achieves optimal cognitive trade-off: \emph{low entropy during deliberation} for efficiency, and \emph{high fidelity at execution} for adaptivity.

\section{Discussion and Conclusion}

We present Introspective Attention Guidance (IAG), a training-free framework that uses internal attention signals in Vision-Language-Action models to refine action generation during inference. Evaluated across 19 real and simulated tasks on both autoregressive and diffusion architectures, IAG significantly improves policy robustness. Our regularization comparisons and attention visualizations support the interpretation that improved cross-modal language-action grounding contributes to the performance gains, without ruling out other regularization effects. Equipped with our fixed, task-agnostic \textbf{IAG\_Adapt} heuristic, IAG serves as a practical, plug-and-play solution. Ultimately, we demonstrate that by treating uncertainty as a structured compass rather than mere noise, foundation models can achieve highly reliable inference-time refinement.

\section{Limitations}

While effective, IAG has three primary limitations. First, it may amplify fundamentally flawed initial attention under severe ambiguity, prematurely locking onto distractors. Second, optimizing within a single generation rollout lacks persistent memory for multi-phase sequential tasks. Finally, gradient-based updates introduce inference latency, posing challenges for high-frequency control and motivating future distillation into feed-forward policies. Inference-time overhead is reported in Appendix~\ref{sec:inference_cost}, and failure cases involving incorrect attention focus are presented in Appendix~\ref{sec:failure_analysis}.

\bibliography{custom}

\clearpage
\appendix
\setcounter{secnumdepth}{1}
\section{Adaptive IAG Heuristic (IAG\_Adapt) Details}
\label{app:adaptive_iag}

A common limitation of inference-time intervention methods is their reliance on tuned hyperparameters, which can vary across tasks or ambiguity levels. We introduce IAG\_Adapt, a lightweight heuristic variant that dynamically computes guidance parameters on the fly. We use one fixed adaptive rule in the reported evaluations; this reduces per-task search but is not claimed to be universally optimal. The adaptive strategy consists of three core components:

\noindent\textbf{1. Adaptive Temperature ($T_{\mathrm{auto}}$):} Determines the sharpening strength based on the initial uncertainty. Highly ambiguous initial states (high entropy) receive softer sharpening to avoid premature commitment, while confident states can be sharpened more aggressively. Let $H_0$ be the initial Shannon entropy of the attention map and $M$ be the attended token count. We compute
\begin{equation}
T_{\mathrm{auto}} = 0.15 + \frac{H_0}{\log M}\times 0.3,
\qquad
\tau_{\mathrm{auto}} = \frac{1}{T_{\mathrm{auto}}}>1,
\end{equation}
where $T_{\mathrm{auto}}$ is the temperature and $\tau_{\mathrm{auto}}$ is the inverse temperature used in the sharpened Softmax.

\noindent\textbf{2. Dynamic Trigger:} Activates guidance only when a meaningful attention drift is detected. We monitor the KL-divergence drift $D_{\mathrm{drift}}$ between the current attention distribution $P_i$ and the initial attention state $P_{\mathrm{init}}$. Guidance is triggered only if $D_{\mathrm{drift}}>0.1H_0$ or if the generation is nearing its final steps ($i\leq 0.2N$), thereby saving computation and avoiding unnecessary perturbations.

\noindent\textbf{3. Gradient Gain Balancing ($\gamma_{\mathrm{auto}}$):} Automatically rescales the guidance gradient relative to the magnitude of the model's native predicted denoising update $v_i$. This prevents unstable overcorrection and ensures the guidance acts as a bounded perturbation:
\begin{equation}
\gamma_{\mathrm{auto}} = 0.15\cdot
\frac{\|\Delta t\cdot v_i\|_2}{\|g_i\|_2+\epsilon}
\end{equation}

For compactness in Algorithm~\ref{alg:adaptive_iag}, $P_i$ and $L_i$ denote the collection of distributions and logits over the selected output-layer heads. Entropies and KL terms are averaged over the same head index set $\mathcal{I}$ used for the entropy and energy definitions in the main paper; the notation does not introduce aggregation over additional layers.

The complete integration of these three mechanisms into the generation loop is detailed in Algorithm~\ref{alg:adaptive_iag}.

\section{Theoretical Analysis of IAG Guidance}
\label{app:theoretical_analysis}

This section characterizes the gradient induced by detached self-sharpening and gives a sufficient condition under which the complete IAG guidance component, including both $E_{\mathrm{intra}}$ and $E_{\mathrm{inter}}$, decreases the mean Shannon entropy of the selected attention distributions. The result concerns the IAG guidance substep; it does not assert that low entropy guarantees semantic correctness or that the model's native denoising update also decreases entropy.

\subsubsection{Detached Self-Sharpening as Entropy Descent}
Let $\mathcal{I}$ denote the same selected heads at the monitored output layer as in the main paper. For an action representation $a$, let $L_h(a)\in\mathbb{R}^K$ be the logits of head $h$ and
\begin{equation}
z_h(a)=\operatorname{Softmax}(L_h(a)).
\end{equation}
Define the mean attention entropy
\begin{equation}
H_{\mathrm{attn}}(a)=\frac{1}{|\mathcal{I}|}\sum_{h\in\mathcal{I}}H(z_h(a)).
\end{equation}
At the current action $a$, the implementation constructs
\begin{equation}
q_h(a)=\operatorname{Softmax}(\tau L_h(a)),\qquad \tau>1,
\end{equation}
and applies stop-gradient to this target. To state the resulting derivative precisely, introduce an auxiliary variable $x$ and define the local surrogate
\begin{equation}
E_{\mathrm{intra}}^{[a]}(x)=\frac{1}{|\mathcal{I}|}\sum_{h\in\mathcal{I}}D_{\mathrm{KL}}(z_h(x)\,\|\,q_h(a)).
\label{eq:local_surrogate}
\end{equation}

\begin{algorithm}[!t]
\caption{Adaptive Introspective Attention Guidance (IAG\_Adapt)}
\label{alg:adaptive_iag}
\begin{algorithmic}[1]
\REQUIRE Observation $o$, pre-trained VLA model $\Phi$, total denoising steps $N$, attended token count $M$
\ENSURE Refined action $a_0$
\STATE Initialize noisy action $a_N\sim\mathcal{N}(0,I)$, $\Delta t\leftarrow -1/N$
\STATE Forward the model at the initial step to obtain logits $L_{\mathrm{init}}$ and attention $P_{\mathrm{init}}$
\STATE Compute initial entropy: $H_0=-\sum P_{\mathrm{init}}\log P_{\mathrm{init}}$
\STATE Compute adaptive temperature: $T_{\mathrm{auto}}=0.15+\frac{H_0}{\log M}\times 0.3$
\STATE Set inverse temperature: $\tau_{\mathrm{auto}}\leftarrow 1/T_{\mathrm{auto}}$
\STATE Initialize cache: $\bar{P}^{\mathrm{sharp}}_{\mathrm{cache}}\leftarrow \operatorname{sg}[\operatorname{Softmax}(\tau_{\mathrm{auto}}L_{\mathrm{init}})]$
\FOR{$i=N$ \TO $1$}
\STATE Set diffusion time $t\leftarrow i/N$
\STATE Forward $\Phi(a_i,t,o)$ to obtain $v_i$, logits $L_i$, and attention $P_i$
\STATE Construct current detached target $\bar{P}^{\mathrm{sharp}}_i\leftarrow \operatorname{sg}[\operatorname{Softmax}(\tau_{\mathrm{auto}}L_i)]$
\STATE Compute attention drift: $D_{\mathrm{drift}}=D_{\mathrm{KL}}(P_i\,\|\,P_{\mathrm{init}})$
\IF{$D_{\mathrm{drift}}>0.1H_0$ \OR $i\leq 0.2N$}
\STATE $E_{\mathrm{intra}}\leftarrow D_{\mathrm{KL}}(P_i\,\|\,\bar{P}^{\mathrm{sharp}}_i)$
\STATE $E_{\mathrm{inter}}\leftarrow D_{\mathrm{KL}}(P_i\,\|\,\bar{P}^{\mathrm{sharp}}_{\mathrm{cache}})$
\STATE Compute IAG descent direction: $g_i=-\nabla_{a_i}(E_{\mathrm{intra}}+\lambda E_{\mathrm{inter}})$
\STATE Compute gradient gain: $\gamma_{\mathrm{auto}}=0.15\cdot\frac{\|\Delta t\cdot v_i\|_2}{\|g_i\|_2+\epsilon}$
\STATE Apply adaptive correction: $\tilde{a}_i=a_i+\gamma_{\mathrm{auto}}g_i$
\ELSE
\STATE $\tilde{a}_i\leftarrow a_i$
\ENDIF
\STATE Update cache: $\bar{P}^{\mathrm{sharp}}_{\mathrm{cache}}\leftarrow\bar{P}^{\mathrm{sharp}}_i$
\STATE Perform standard denoising update: $a_{i-1}=\tilde{a}_i+\Delta t\cdot\Phi(\tilde{a}_i,t,o)$
\ENDFOR
\RETURN $a_0$
\end{algorithmic}
\end{algorithm}
Here, $q_h(a)$ is held fixed while differentiating with respect to $x$, exactly matching the backward-pass semantics of $\operatorname{sg}[\cdot]$.

\begin{proposition}[Gradient equivalence of detached self-sharpening]
\label{pro:intra=entropy}
For the forward KL objective in Equation~\eqref{eq:local_surrogate},
\begin{equation}
\left.\nabla_{x}E_{\mathrm{intra}}^{[a]}(x)\right|_{x=a}
=(\tau-1)\nabla_{a}H_{\mathrm{attn}}(a).
\label{eq:gradient_equivalence}
\end{equation}
Consequently, the negative intra-step gradient is exactly a positive rescaling of the negative mean-entropy gradient.
\end{proposition}

\begin{proof}
It is sufficient to prove the identity for one head and then average over $h$. Fix a head and abbreviate
\begin{equation}
\begin{aligned}
\ell &= L_h(a), \qquad z=\operatorname{Softmax}(\ell),\\
q &= \operatorname{Softmax}(\tau\ell).
\end{aligned}
\end{equation}
During differentiation, $q$ is fixed by stop-gradient. The Softmax Jacobian is
\begin{equation}
J_{z}=\frac{\partial z}{\partial\ell}
=\operatorname{diag}(z)-zz^{\top}.
\end{equation}
This matrix is symmetric and satisfies
\begin{equation}
J_{z}1=0,
\label{eq:softmax_jacobian_nullspace}
\end{equation}
because the entries of $z$ sum to one.

For the forward KL divergence,
\begin{equation}
D_{\mathrm{KL}}(z\|q)=\sum_k z_k\log\frac{z_k}{q_k},
\end{equation}
and therefore
\begin{equation}
\nabla_{z}D_{\mathrm{KL}}(z\|q)=\log z-\log q+1.
\end{equation}
Let
\begin{equation}
A=\log\sum_j e^{\ell_j},\qquad B=\log\sum_j e^{\tau\ell_j}.
\end{equation}
Then
\begin{equation}
\log z=\ell-A1,\qquad
\log q=\tau\ell-B1.
\end{equation}
Applying the chain rule and using Equation~\eqref{eq:softmax_jacobian_nullspace},
\begin{align}
\nabla_{\ell}D_{\mathrm{KL}}(z\|q)
&=J_{z}^{\top}(\log z-\log q+1)\\
&=J_{z}[(1-\tau)\ell+(B-A+1)1]\\
&=(1-\tau)J_{z}\ell.
\label{eq:kl_logit_gradient}
\end{align}
The Shannon entropy is
\begin{equation}
H(z)=-\sum_k z_k\log z_k,
\end{equation}
so
\begin{equation}
\nabla_{z}H(z)=-\log z-1.
\end{equation}
Again applying the chain rule,
\begin{align}
\nabla_{\ell}H(z)
&=-J_{z}(\log z+1)\\
&=-J_{z}[\ell+(1-A)1]\\
&=-J_{z}\ell.
\label{eq:entropy_logit_gradient}
\end{align}
Combining Equations~\eqref{eq:kl_logit_gradient} and~\eqref{eq:entropy_logit_gradient} gives
\begin{equation}
\nabla_{\ell}D_{\mathrm{KL}}(z\|q)=(\tau-1)\nabla_{\ell}H(z).
\end{equation}
Finally, applying the chain rule through each $L_h(x)$, evaluating at $x=a$, and averaging over $h\in\mathcal{I}$ yields Equation~\eqref{eq:gradient_equivalence}.
\end{proof}

\subsubsection{Sufficient Condition for Full-Guidance Entropy Descent}

The preceding result isolates the intra-step component. We next retain the complete guidance energy
\begin{equation}
E_{\mathrm{total}}(a)=E_{\mathrm{intra}}(a)+\lambda E_{\mathrm{inter}}(a),\qquad \lambda\geq 0.
\end{equation}
At the current action $a$, define
\begin{equation}
g_H=\nabla_{a}H_{\mathrm{attn}}(a),\qquad
g_I=\nabla_{a}E_{\mathrm{inter}}(a).
\end{equation}
By Proposition~\ref{pro:intra=entropy}, the full IAG guidance direction is
\begin{equation}
d=-\nabla_{a}E_{\mathrm{total}}(a)
=-[(\tau-1)g_H+\lambda g_I].
\end{equation}

\begin{proposition}[Full-guidance entropy-descent condition]
\label{pro:Full-Guidance Entropy Descent}
Assume that $H_{\mathrm{attn}}$ is continuously differentiable in a neighborhood of $a$. Define the alignment quantity
\begin{equation}
A(a)=(\tau-1)\|g_H\|_2^2+\lambda\langle g_H,g_I\rangle.
\end{equation}
If
\begin{equation}
A(a)>0,
\label{eq:positive_alignment_condition}
\end{equation}
then $d$ is a strict descent direction for the mean attention entropy. Moreover, there exists $\delta>0$ such that
\begin{equation}
H_{\mathrm{attn}}(a+\eta_2d)<H_{\mathrm{attn}}(a+\eta_1d)
\label{eq:local_monotonic_entropy_descent}
\end{equation}
for every $0\leq\eta_1<\eta_2\leq\delta$. Thus, the entropy decreases monotonically over a nonzero interval of positive guidance step sizes, rather than only satisfying a pointwise directional statement.
\end{proposition}

\begin{proof}
Define the one-dimensional restriction of the entropy to the guidance ray,
\begin{equation}
\phi(\eta)=H_{\mathrm{attn}}(a+\eta d),\qquad \eta\geq 0.
\end{equation}
Here $a$ is the fixed starting point and $d$ is the fixed direction computed at that point. Let $x(\eta)=a+\eta d$, with components $x_i(\eta)=a_i+\eta d_i$. The multivariate chain rule gives
\begin{align}
\phi'(\eta)
&=\sum_i \frac{\partial H_{\mathrm{attn}}}{\partial x_i}(x(\eta))\frac{dx_i(\eta)}{d\eta}\\
&=\left.\nabla_{x}H_{\mathrm{attn}}(x)^{\top}\right|_{x=a+\eta d}d,
\label{eq:phi_derivative}
\end{align}
because $dx_i(\eta)/d\eta=d_i$. At the starting point $\eta=0$,
\begin{align}
\phi'(0)
&=g_H^{\top}d\\
&=-g_H^{\top}[(\tau-1)g_H+\lambda g_I]\\
&=-\left[(\tau-1)\|g_H\|_2^2+\lambda\langle g_H,g_I\rangle\right]\\
&=-A(a)<0.
\end{align}
Because $H_{\mathrm{attn}}$ is continuously differentiable, $\phi'$ is continuous at $0$. Therefore, there exists $\delta>0$ such that
\begin{equation}
\phi'(\eta)<0,\qquad \forall\eta\in[0,\delta].
\end{equation}
For any $0\leq\eta_1<\eta_2\leq\delta$, the fundamental theorem of calculus yields
\begin{equation}
\phi(\eta_2)-\phi(\eta_1)=\int_{\eta_1}^{\eta_2}\phi'(s)\,ds<0,
\end{equation}
which proves Equation~\eqref{eq:local_monotonic_entropy_descent}.
\end{proof}

\begin{corollary}[An explicit conservative step-size interval]
Under the assumptions of Proposition~\ref{pro:Full-Guidance Entropy Descent}, additionally suppose that $\nabla H_{\mathrm{attn}}$ is $L$-Lipschitz along the considered guidance segment. If $A(a)>0$, then every step size satisfying
\begin{equation}
0\leq\eta\leq\frac{A(a)}{2L\|d\|_2^2}
\label{eq:conservative_stepsize}
\end{equation}
and remaining inside that neighborhood obeys
\begin{equation}
\phi'(\eta)\leq-\frac{A(a)}{2}<0,
\end{equation}
and hence
\begin{equation}
H_{\mathrm{attn}}(a+\eta d)\leq H_{\mathrm{attn}}(a)-\frac{\eta A(a)}{2}.
\label{eq:explicit_entropy_decrease}
\end{equation}
\end{corollary}

\begin{proof}
Define the gradient displacement
\begin{equation}
\Delta_H(\eta)=\nabla H_{\mathrm{attn}}(a+\eta d)-\nabla H_{\mathrm{attn}}(a).
\end{equation}
Using Equation~\eqref{eq:phi_derivative}, the Cauchy--Schwarz inequality, and $L$-Lipschitz continuity,
\begin{align}
|\phi'(\eta)-\phi'(0)|&\leq\|\Delta_H(\eta)\|_2\|d\|_2\\
&\leq L\eta\|d\|_2^2.
\end{align}
Combining this bound with $\phi'(0)=-A(a)$ gives
\begin{equation}
\phi'(\eta)\leq-A(a)+L\eta\|d\|_2^2.
\end{equation}
Substituting Equation~\eqref{eq:conservative_stepsize} yields $\phi'(\eta)\leq-A(a)/2$. Integrating this inequality from $0$ to $\eta$ proves Equation~\eqref{eq:explicit_entropy_decrease}.
\end{proof}

\noindent\textbf{Interpretation and scope.} The sufficient condition in Equation~\eqref{eq:positive_alignment_condition} permits the inter-step term to either support or partially oppose entropy descent. If $\langle g_H,g_I\rangle\geq 0$, the inter-step term preserves or strengthens the descent property. If this inner product is negative, the intra-step contribution must dominate the opposing component. By Cauchy--Schwarz, a simpler but more conservative sufficient condition is
\begin{equation}
\lambda\|g_I\|_2<(\tau-1)\|g_H\|_2.
\end{equation}
These results establish a conditional entropy-decrease property of the complete IAG guidance substep. They characterize concentration of the selected attention distributions, not semantic correctness: a low-entropy distribution can still concentrate on an incorrect token or object.

\subsubsection{IAG as Energy-Based Score Correction}

The total energy also admits the standard energy-tilting interpretation. Define
\begin{equation}
p_e(a\mid o)\propto p(a\mid o)\exp[-\gamma E_{\mathrm{total}}(a)].
\end{equation}
Then
\begin{equation}
\begin{aligned}
\nabla_{a}\log p_e(a\mid o)
&=\nabla_{a}\log p(a\mid o)\\
&\quad-\gamma\nabla_{a}E_{\mathrm{total}}(a).
\end{aligned}
\end{equation}
which explains the negative guidance sign in the main paper's guided update. This identity does not, by itself, imply monotonic improvement in task success, semantic grounding, or entropy across the complete denoising step; those properties depend on the model update and are evaluated empirically.

\vspace{7pt}
\section{Hyperparameter Sensitivity Analysis}
\label{sec:ablation_hyper}
\vspace{8pt}

\begin{figure}[t]
    \centering
    \includegraphics[width=\linewidth]{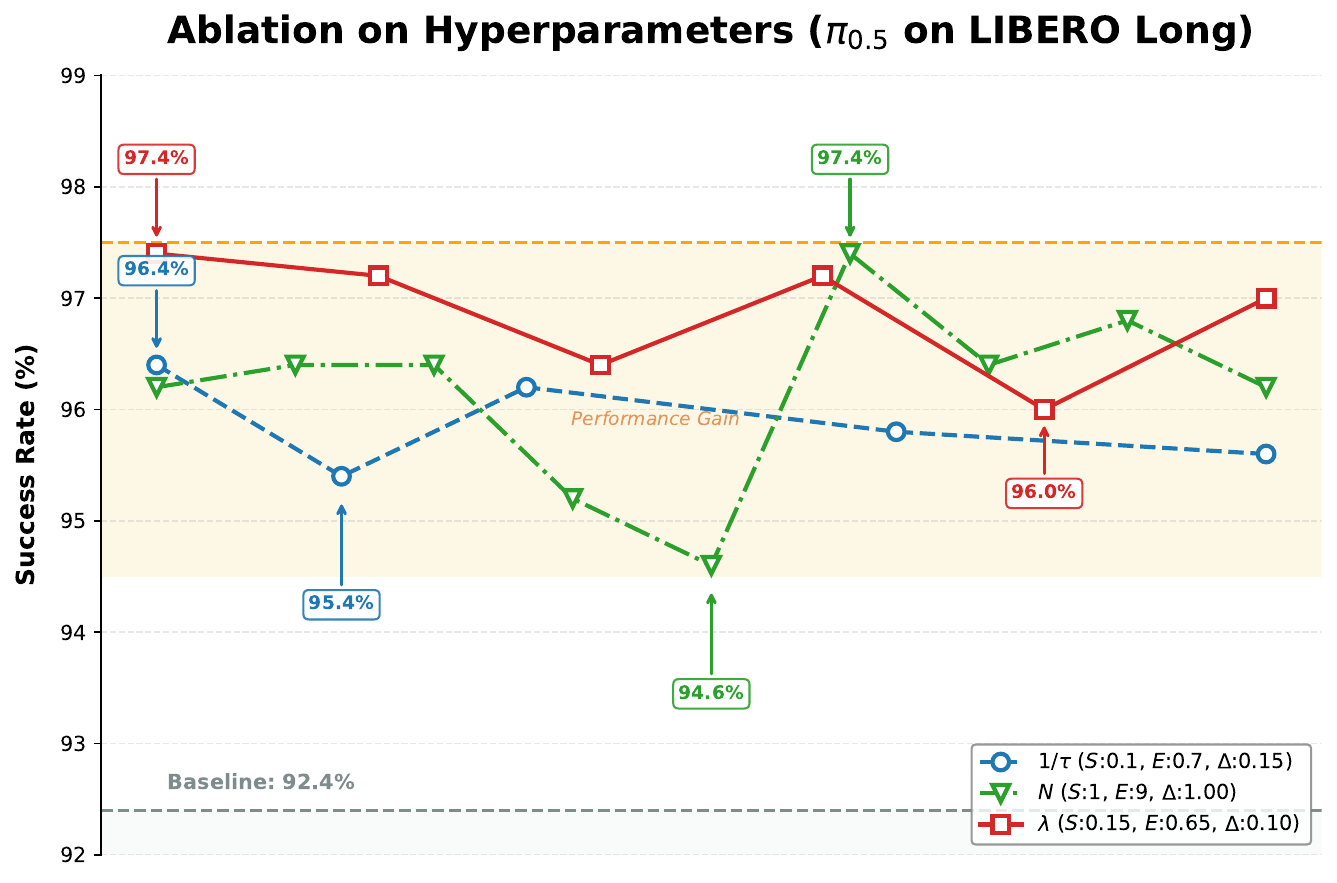}
    \caption{\textbf{Hyperparameter sensitivity analysis of hand-tuned IAG.} Success rates (\%) are evaluated across three parameters: $1/\tau$, $N$, and $\lambda$. While $1/\tau$ and $\lambda$ exhibit clear optima (peaking near $1/\tau=0.1$ and $\lambda=0.15$), $N$ requires balancing early intervention against late-stage perturbation. All tested settings remain above the baseline (dashed line), showing stability within the evaluated ranges.}
    \label{fig:hypermeter_curve}
\end{figure}

To assess the practical robustness of manual Introspective Attention Guidance (IAG) configurations, we conduct an ablation over three key hyperparameters: the temperature $T=1/\tau$, the number of guidance steps $N$, and the balance weight $\lambda$. As shown in Figure~\ref{fig:hypermeter_curve}, IAG remains above the vanilla diffusion baseline across all tested configurations in this sweep.

For the temperature $T=1/\tau$, which controls the sharpness of attention distributions, performance peaks at $96.4\%$ when $1/\tau=0.1$ and remains consistently high ($>95.4\%$) across the tested range $[0.05,0.65]$. This indicates that moderate attention sharpening best captures the model's internal certainty. Similarly, the balance weight $\lambda$---which trades off intra-step sharpening and inter-step consistency---achieves its highest success rate ($97.4\%$) at $\lambda=0.15$. Performance gently declines as $\lambda$ increases, suggesting that prioritizing intra-step refinement yields stronger baseline stabilization in this specific setting.

In contrast, the guidance step count $N$ reveals a more nuanced temporal trade-off. Applying guidance too early (e.g., $N=1$--$3$) provides limited benefit due to underdeveloped attention structures, while intervening too late (e.g., $N=8$--$9$) risks disrupting an already converged, low-noise trajectory. The optimal performance ($97.4\%$ at $N=6$) emerges from a middle ground, where the model has formed meaningful initial attention patterns but remains highly receptive to refinement. This highlights the delicate balance of \emph{when} to introspect: early enough to influence the macro denoising path, yet late enough to leverage stable internal signals.

\section{DROID Open-loop Trajectory Visualization}
\label{app:droid_visualization}
\vspace{8pt}

To complement the closed-loop success-rate evaluation in the main text, we further examine whether IAG improves real-world trajectory prediction in an open-loop setting. Specifically, we evaluate on a representative DROID manipulation episode where the robot is instructed to \emph{``Put the candy bar on the left side of the first shelf.''}

\begin{figure}[t]
    \centering
    \includegraphics[width=\linewidth]{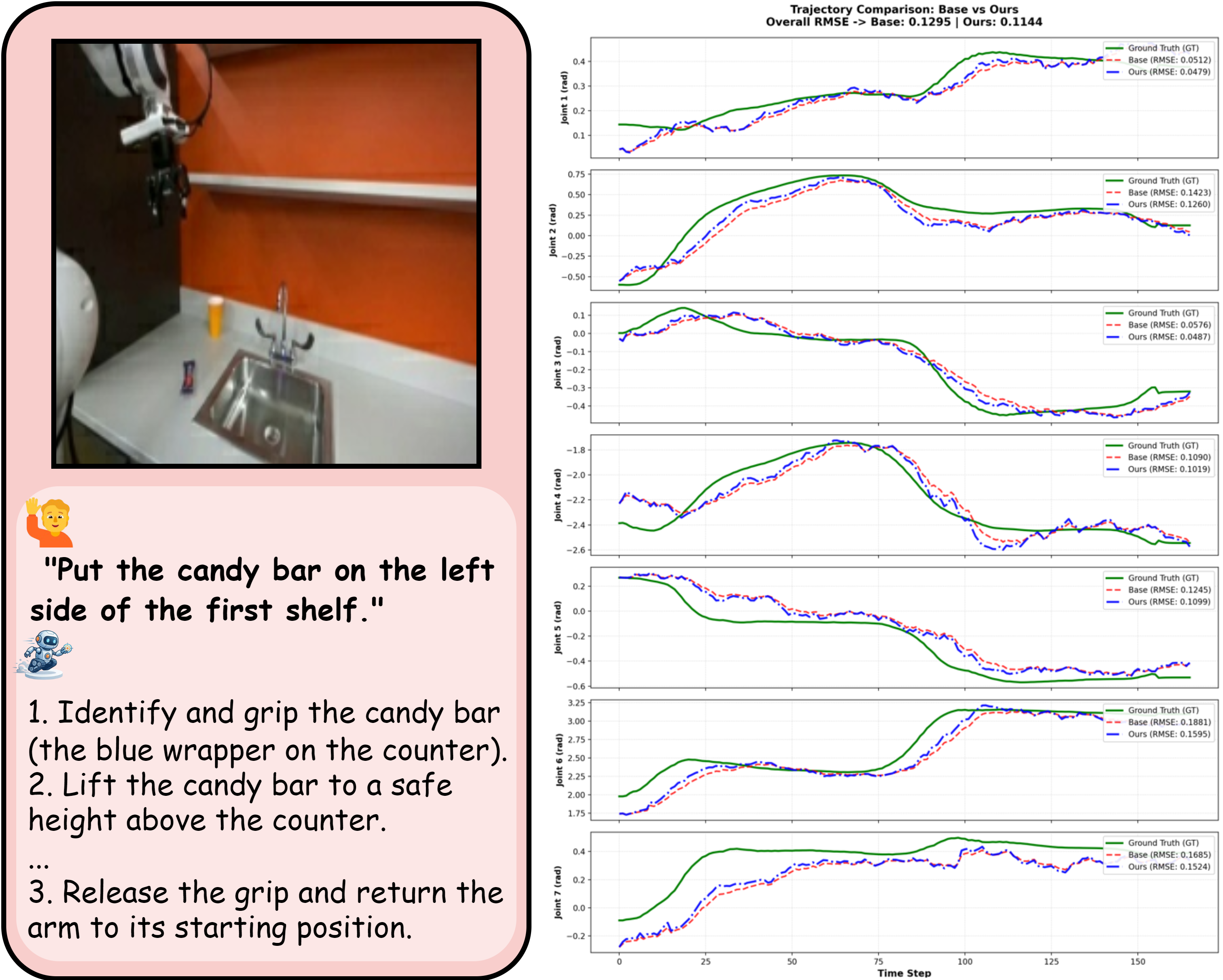}
    \caption{\textbf{Open-loop trajectory prediction on DROID.} The left panel shows the visual observation. The right panel compares the ground-truth joint trajectories with predictions. IAG closely follows the ground truth, reducing the overall RMSE from 0.1295 to 0.1144, leading to smoother and more goal-aligned real-world motion.}
    \label{fig:droid_trajectory}
\end{figure}

As shown in Figure~\ref{fig:droid_trajectory}, the base policy roughly follows the overall motion trend but exhibits larger deviations from the ground-truth human joint trajectories, especially during the middle and late stages of execution. In contrast, IAG produces smoother and more goal-aligned joint trajectories, reducing the overall RMSE from 0.1295 to 0.1144. Together with the task-level results reported elsewhere, this open-loop example suggests that IAG can also stabilize low-level predicted kinematics on recorded real-world robot data.

\section{Detailed Closed-loop Success-rate Results}
\label{app:closed_loop_details}

The main paper provides a summarized view of closed-loop success rates. Here, we provide the comprehensive breakdown to validate that IAG's gains are not limited to LIBERO-style simulation but extend robustly to multi-task simulated control (MetaWorld-MT50), physical manipulation simulation (NVIDIA IsaacLab), and fine-grained object adjustment (RoboTwin).

To provide a controlled comparison, we give competing inference-time baselines a competitive tuning budget. Entropy Minimization directly optimizes attention concentration, while Latent $L_2$ Regularization constrains the action-space update with a latent-space stabilization objective. Both guidance-based baselines use the same adaptive heuristic

\begin{table}[t]
\centering
\caption{Success Rate (\%) comparison on \textbf{MetaWorld-MT50}. IAG\_Adapt achieves the highest success rates across all difficulty tiers.}
\label{tab:metaworld_ablation}
\resizebox{\linewidth}{!}{
\begin{tabular}{lcccccc}
\toprule
\textbf{Task Suite} & \textbf{Base ($\pi_{0.5}$)} & \textbf{Ent. Min.} & \textbf{Temp. Ann.} & \textbf{Score Sm.} & \textbf{Latent $L_2$} & \textbf{Ours (IAG)} \\
\midrule
MT50-Easy & 68.2 & 72.1 & 58.4 & 65.3 & 71.5 & \textbf{74.5} \\
MT50-Medium & 37.3 & 42.0 & 30.5 & 35.8 & 40.8 & \textbf{44.8} \\
MT50-Hard & 41.7 & 45.6 & 35.2 & 39.4 & 44.5 & \textbf{48.2} \\
MT50-Very Hard & 28.0 & 32.5 & 22.0 & 26.5 & 31.8 & \textbf{35.6} \\
\midrule
\textbf{Average} & 43.8 & 48.0 & 31.5 & 41.7 & 47.1 & \textbf{50.8} \\
\bottomrule
\end{tabular}}
\end{table}

\begin{table}[t]
\centering
\caption{Success Rate (\%) comparison on \textbf{NVIDIA IsaacLab} (\texttt{pi05-arena-gr1-microwave}).}
\label{tab:isaaclab_ablation}
\resizebox{\linewidth}{!}{
\begin{tabular}{lcccccc}
\toprule
\textbf{Task} & \textbf{Base ($\pi_{0.5}$)} & \textbf{Ent. Min.} & \textbf{Temp. Ann.} & \textbf{Score Sm.} & \textbf{Latent $L_2$} & \textbf{Ours} \\
\midrule
Open Micro. & 74.0 & 72.0 & 56.0 & 64.0 & 70.0 & \textbf{82.0} \\
\bottomrule
\end{tabular}}
\end{table}

\begin{table}[t]
\centering
\caption{Success Rate (\%) comparison on \textbf{RoboTwin} (\texttt{adjust\_bottle} task).}
\label{tab:robotwin_ablation}
\resizebox{\linewidth}{!}{
\begin{tabular}{lcccccc}
\toprule
\textbf{Task} & \textbf{Base ($\pi_{0.5}$ SFT)} & \textbf{Ent. Min.} & \textbf{Temp. Ann.} & \textbf{Score Sm.} & \textbf{Latent $L_2$} & \textbf{Ours} \\
\midrule
Adj. Bottle & 85.94 & 84.12 & 68.35 & 82.50 & 83.15 & \textbf{88.86} \\
\bottomrule
\end{tabular}}
\end{table}

\noindent (IAG\_Adapt) as IAG, allowing us to isolate the effect of the underlying objective. Temperature Annealing modifies the attention temperature without gradient-based correction, and Score Smoothing applies temporal smoothing to the inference trajectory. For the non-guidance baselines, we perform exhaustive grid searches and report their best-tuned configurations. Under this competitive protocol, IAG\_Adapt achieves the highest success rates across the evaluated environments (Tables~\ref{tab:metaworld_ablation} to~\ref{tab:robotwin_ablation}).

\section{Additional Attention Visualization}
\label{app:attention_visualization}

\begin{figure}[t]
    \centering
    \includegraphics[width=\linewidth]{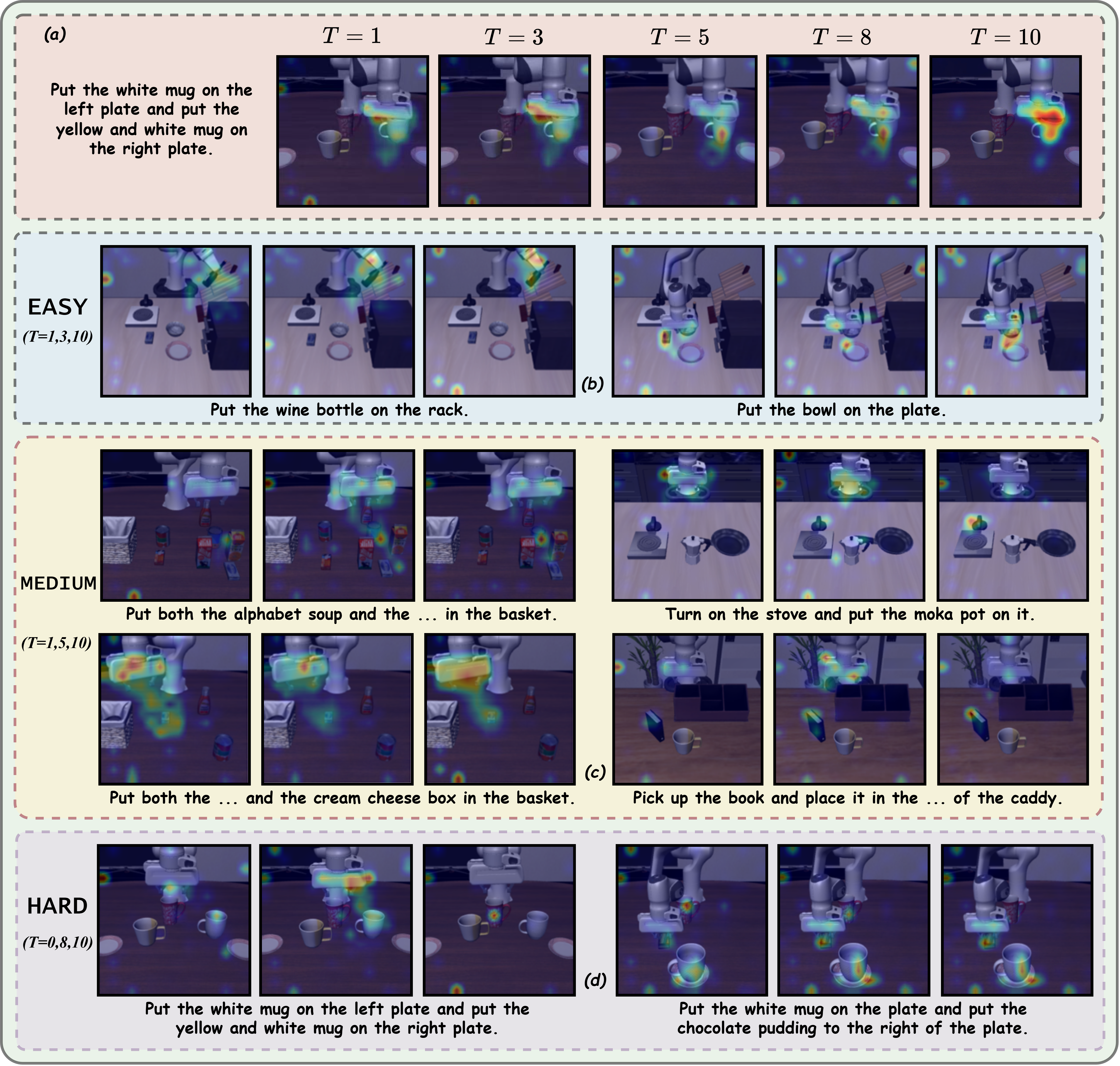}
    \caption{\textbf{Cross-time attention evolution.} IAG gradually filters perceptual noise and sharpens focus towards semantically relevant objects as denoising progresses.}
    \label{fig:cross_time_attention}
\end{figure}

To further analyze how IAG corrects attention over generation steps, we provide fine-grained temporal visualizations in Figure~\ref{fig:cross_time_attention}. Unlike the representative cases in the main text, this figure focuses on the step-by-step temporal evolution under different task difficulties.

For standard/easy tasks, attention quickly converges to the correct interaction area. For medium/hard tasks (where visual ambiguity is high), the complete generation process initially explores several plausible regions (high entropy) before suppressing distractors and stabilizing on the correct target. These examples illustrate that the native refinement dynamics can change the dominant attention mode, while the IAG concentration and consistency terms regularize and stabilize the emerging mode. They should not be read as evidence that $E_{\mathrm{inter}}$ independently identifies the semantically correct object. Overall, the visualizations provide qualitative evidence by making the model's attention trajectory more transparent.

\section{Analysis of Inference Cost}
\label{sec:inference_cost}

Given that our framework is training-free with respect to the underlying policy, we characterize the inference-time overhead of each introspective component. We measure wall-clock rollout latency and multi-task accuracy on the \texttt{LIBERO-Spatial} suite using a single RTX 4090D GPU.

As shown in Table~\ref{tab:latency}, inter-step guidance increases average rollout latency from 12.87 s to 14.79 s (+14.9\%) while accuracy rises from 96.9\% to 98.1\%. Full IAG reaches 15.25 s per rollout (+18.5\% relative to the base) and achieves 98.6\% accuracy. These measurements quantify the accuracy--latency trade-off under the reported hardware and rollout configuration. They do not establish universal real-time suitability: deployment feasibility depends on the required control frequency, action-chunk execution, system-level parallelism, and hardware.
\begin{table}[htbp]
\centering
\caption{Inference latency (seconds) and accuracy (\%) on \texttt{LIBERO-Spatial} (RTX 4090D).}
\label{tab:latency}
\begin{tabular}{lcc}
\toprule
\textbf{Model} & \textbf{Latency (s)} & \textbf{Accuracy (\%)} \\
\midrule
$\pi_{0.5}$ (Baseline) & 12.87 & 96.9 \\
+ Inter-step Guidance & 14.79 & 98.1 \\
\textbf{Full IAG (Ours)} & \textbf{15.25} & \textbf{98.6} \\
\bottomrule
\end{tabular}
\end{table}

\section{Failure Analysis on LIBERO-Long}
\label{sec:failure_analysis}

Despite a substantial $+4.6\%$ performance gain on the challenging \texttt{LIBERO-Long} benchmark, IAG is not immune to failure modes---particularly in tasks requiring \textbf{fine-grained object disambiguation} or \textbf{multi-step compositional reasoning}, as highlighted in our \emph{Limitations} section.

\begin{figure}[htbp]
    \centering
    \includegraphics[width=\linewidth]{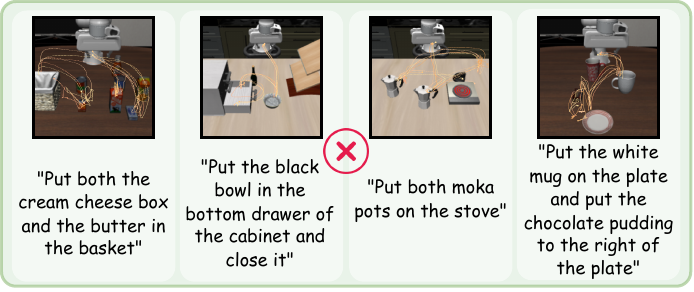}
    \caption{\textbf{Failure cases on LIBERO-Long.} (Left) Misinterpreting visually similar objects due to biased priors (over-decisiveness trap). (Right) Forgetting to execute the second phase of a compositional task (``close it'') after successfully placing the bowl.}
    \label{fig:failure_cases}
\end{figure}

As illustrated in Figure~\ref{fig:failure_cases}, consider the instruction: \emph{``Put both the cream cheese box and the butter in the basket.''} While IAG correctly identifies the basket, it sometimes conflates the cream cheese box with visually similar containers (e.g., yogurt cups). We refer to this failure mode as the \textbf{over-decisiveness trap}: the generated attention and action trajectory become concentrated and coherent, but remain aligned with a visually similar distractor. This behavior does not occur in all ambiguous cases. As shown in Figure~\ref{fig:cross_time_attention}, the native refinement process together with the full IAG objective can often suppress distractors and establish a task-relevant attention mode. However, when the base policy's biased visual prior persists throughout refinement and no correct competing mode emerges, IAG may stabilize the remaining incorrect alignment. In particular, the inter-step term regularizes cross-step evolution rather than independently verifying which object is semantically correct.

Similarly, in tasks like \emph{``Put the black bowl in the bottom drawer and close it,''} IAG often succeeds in placing the bowl but fails to close the drawer. This reveals a limitation in temporal compositionality: IAG operates within a single action generation rollout and lacks persistent multi-step memory. Thus, once the primary object manipulation is complete, attention may collapse, causing the policy to overlook residual sequential instructions. Importantly, these failures manifest as coherent but misaligned plans (rather than random jitter), offering clear pathways for future improvement via external verification modules.

\end{document}